\documentclass[lettersize,journal]{IEEEtran}
\usepackage[T1]{fontenc}
\usepackage{amsmath,amsfonts}
\usepackage{array}
\usepackage[caption=false,font=normalsize,labelfont=sf,textfont=sf]{subfig}
\usepackage{textcomp}
\usepackage{stfloats}
\usepackage{url}
\usepackage{graphicx}
\usepackage{tabularx}
\usepackage{booktabs}
\usepackage[hidelinks]{hyperref}
\hypersetup{pdftitle={The Evolution of Multisource Remote Sensing Change Analysis: From Change Detection to Change Understanding},
 pdfauthor={Yongjie Zheng, Hao Liu, Sicong Liu, and Lorenzo Bruzzone}}
\usepackage{cite}
\usepackage{xcolor}
\usepackage{colortbl}
\definecolor{matA}{RGB}{226,241,232}
\definecolor{matB}{RGB}{176,217,193}
\definecolor{matC}{RGB}{120,186,148}
\providecommand{\revisioncolorname}{black}
\DeclareRobustCommand{\revision}[1]{\textcolor{\revisioncolorname}{#1}}
\newcommand{\revisioncolor}{\color{\revisioncolorname}}
\usepackage[normalem]{ulem}
\makeatletter
\newcommand{\tableinfigure}{\def\@captype{table}}
\makeatother
\begin{document}

\title{The Evolution of Multisource Remote Sensing Change Analysis: From Change Detection to Change Understanding}

\author{Yongjie~Zheng,~\IEEEmembership{Student Member,~IEEE,}
        Hao~Liu,~\IEEEmembership{Student Member,~IEEE,}
    Sicong~Liu,~\IEEEmembership{Senior Member,~IEEE,}

    and~Lorenzo~Bruzzone,~\IEEEmembership{Fellow,~IEEE}
\thanks{Yongjie Zheng and Hao Liu are co-first authors.}
\thanks{This work was supported in part by the European Space Agency (ESA) Climate Change Initiative (CCI+) New Essential Climate Variables (ECVs) High Resolution Land Cover (HRLC), and in part by the Shanghai Rising-Star Program (21QA1409100). (\textit{Corresponding authors: Lorenzo Bruzzone, Sicong Liu})}
\thanks{Lorenzo Bruzzone, Yongjie Zheng, and Hao Liu are with the Department of Information Engineering and Computer Science, University of Trento, 38123 Trento, Italy
(e-mail: lorenzo.bruzzone@unitn.it; yongjie.zheng@unitn.it; hao.liu@unitn.it).}
\thanks{Sicong Liu is with the College of Surveying and Geoinformatics, Tongji University, Shanghai 200092, China
(e-mail: sicong.liu@tongji.edu.cn).}
}

\markboth{}%
{Zheng \MakeLowercase{\textit{et al.}}: Multisource Remote Sensing Change Analysis}

% Show the IEEE submission notice once in the first-page header area.
\AddToHookNext{shipout/foreground}{%
  \put(0,-37){\makebox[\paperwidth][c]{%
    \shortstack[c]{\footnotesize This work has been submitted to the IEEE for possible publication.\\
                   \footnotesize Copyright may be transferred without notice, after which this version may no longer be accessible.}}}%
}
\maketitle

\begin{abstract}
\revision{Monitoring the Earth's surface increasingly relies on multisource remote sensing, because no single sensor provides both all-weather coverage and sufficiently detailed measurements. However, multisource observations are not directly comparable: differences in sensing mechanism, spatial resolution, registration accuracy, and acquisition time produce false changes that obscure real ones. Many applications also require information beyond binary change maps, including the type of change, its temporal evolution, and a description in natural language. Change analysis is therefore moving from change detection (CD) toward change understanding (CU), which extends change localization to semantic, temporal, and language-driven interpretation. This survey groups existing work into four task families, namely binary, multiclass, time-series, and language-driven change analysis, and reviews representative public benchmarks for each family. Methods are reviewed according to four research questions: how to represent change, how to align and integrate multisource and multitemporal data, how to decompose a change task into related sub-tasks, and how to learn from limited labels. We further review how visual foundation models, vision--language models, and multimodal large language models are adapted to change localization, open-vocabulary recognition and description, and instruction-driven interpretation. Finally, we compare evaluation measures and reference data across tasks and discuss open challenges.}
\end{abstract}


\section{Introduction}\label{sec:introduction}

\begin{figure}[t]
    \centering
    \includegraphics[width=0.48\textwidth]{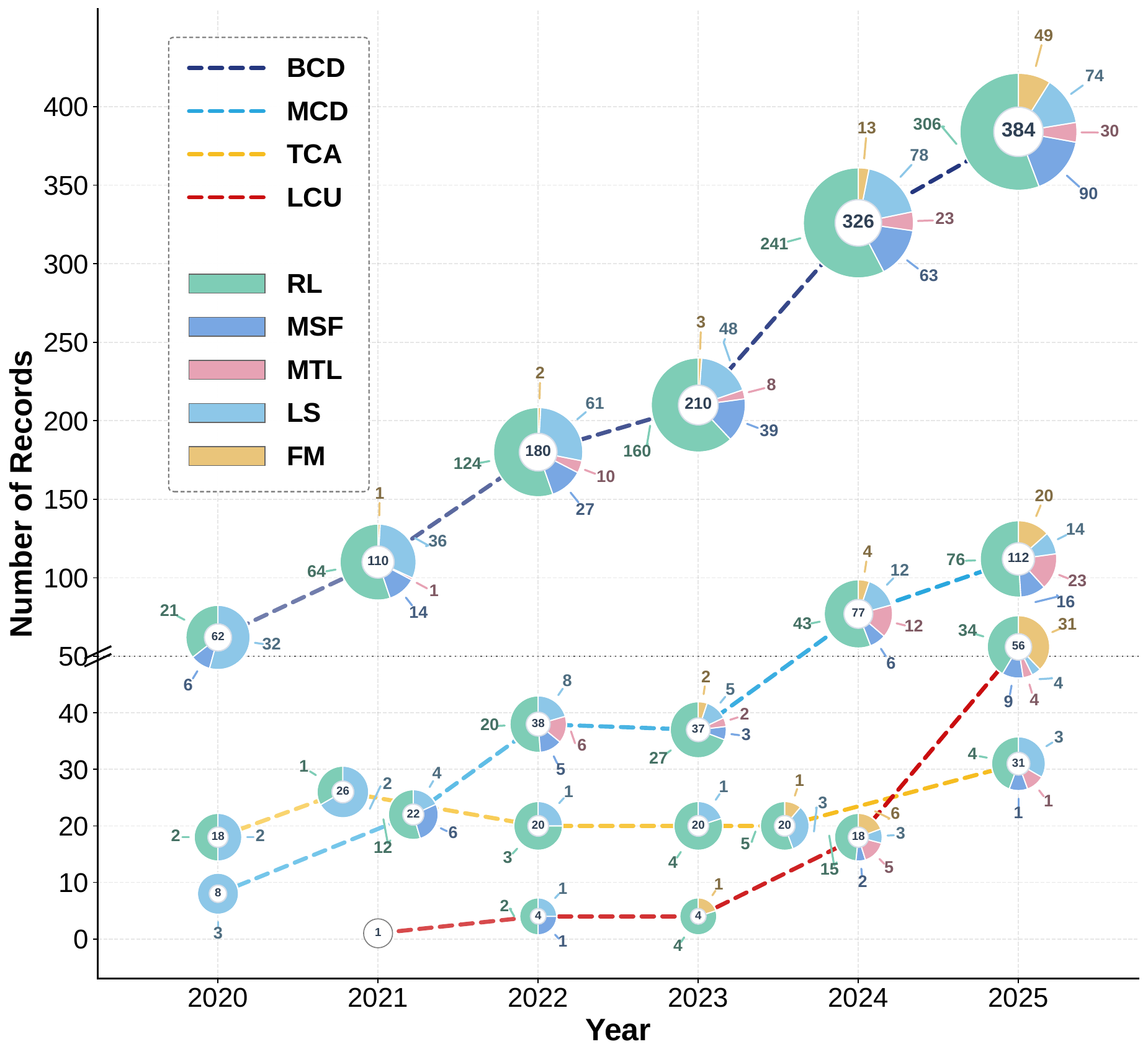}
    \caption{\revision{Publication trends in four change-analysis tasks based on Web of Science Core Collection topic searches for 2020--2025. Dashed curves and pie-center values indicate annual record counts for binary change detection (BCD), multiclass change detection (MCD), time-series change analysis (TCA), and language-driven change understanding (LCU). Pie slices represent non-exclusive keyword matches for five groups of methodological keywords: representation learning (RL), multisource fusion (MSF), multi-task learning (MTL), limited supervision (LS), and foundation models (FM).}}
    \label{fig:literature_statistics}
\end{figure}

\subsection{Background and Motivation}

Remote sensing change detection (CD) aims to identify surface changes from observations acquired at different times. It has supported applications such as urban monitoring, land-cover transition analysis, disaster assessment, ecological observation, agriculture, and infrastructure updating~\cite{bruzzone2013vhr,lv2021land,cheng2024cdreview}, as well as planetary surface monitoring beyond Earth observation~\cite{long2026cghucd,long2026marsstreak}. Recent progress has been largely driven by deep learning, particularly in high-resolution optical settings where models predict dense change maps from registered image pairs~\cite{zhang2020ifn,bandara2022changeformer}. However, in practical scenarios, change analysis often involves multisource data, i.e., data from distinct sensors, platforms, or products, such as multispectral, synthetic aperture radar (SAR), hyperspectral, and elevation data, acquired with different sensing mechanisms, acquisition conditions, and registration accuracies~\cite{liu2019review,jiang2024multisource,lv2022hetecd}. Under these conditions, an observed difference may reflect either a real surface change or a discrepancy introduced by the observation process.

Applications also require information beyond changed and unchanged pixels.
Disaster response needs affected objects and damage levels~\cite{gupta2019xbd,chen2025bright}. Land-use monitoring requires from--to semantic transitions~\cite{daudt2019hrscd,yang2021second,tian2022hiucd}. Urban analysis may involve explicit detection of construction, demolition and height variation~\cite{tian2022hiucd,liu2025hatformer}. Environmental monitoring often requires identifying when a change started, how it evolved, and whether it persisted~\cite{chen2024featuretracking,hermosilla2026c2c}.

Conventional change-analysis methods provide this information only in part. They developed along several methodological lines, including Bayesian automatic thresholding~\cite{bruzzone2000difference} and semiparametric density estimation~\cite{bruzzone2002semiparametric}, polar-domain change vector analysis (CVA)~\cite{bovolo2007theoretical}, land-cover transition modeling~\cite{bruzzone1997iterative}, and very-high-resolution (VHR) change-analysis frameworks~\cite{bruzzone2013vhr}. These studies established fundamental principles for change representation, statistical inference, and transition modeling. However, most of these methods were designed for specific detection objectives and generate predefined outputs, such as binary change maps, change vectors, or fixed transition labels. Such outputs locate and characterize observable differences, but offer limited support for interpreting the semantic meaning and temporal evolution of change.

\begin{figure*}[!t]
\centering
\includegraphics[width=\textwidth]{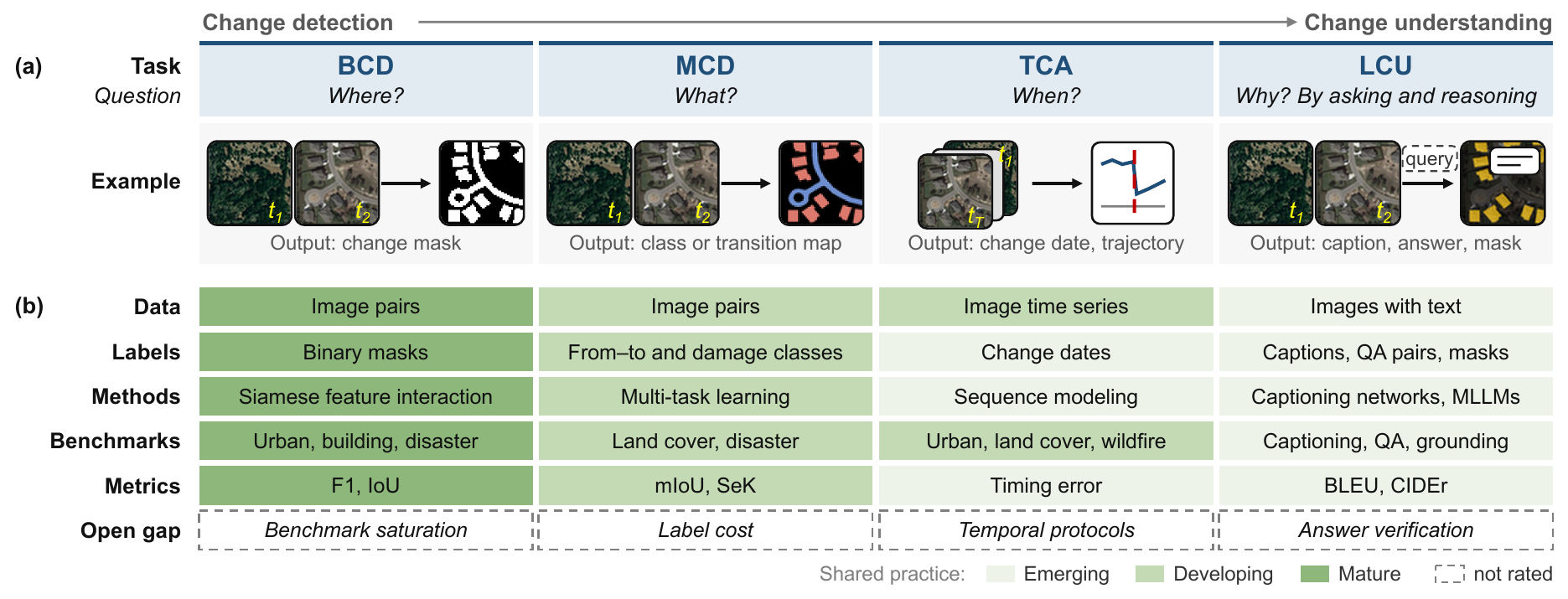}
\caption{\revision{From change detection to change understanding. (a) The four task families, the question each addresses, and an example of its output on one image pair from LEVIR-MCI~\cite{liu2024changeagent}; the TCA and LCU outputs are schematic. (b) Maturity of practice for data, labels, methods, benchmarks, and metrics; the BCD ratings refer to optical bi-temporal benchmarks. \textit{Emerging}: limited public resources and little shared practice; \textit{developing}: several resources whose comparability is limited by differences in labels, protocols, or metrics; \textit{mature}: established practice that supports comparison across studies.}}
\label{fig:gap_matrix}
\end{figure*}

\subsection{Scope and Taxonomy of the Survey}
\label{subsec:cu-scope}

\revision{Change understanding (CU) extends binary change detection (BCD), which localizes change, to the semantic, temporal, and language-driven interpretation of surface change. In this survey, CU involves a task that (i) uses multitemporal observations of the same area, (ii) produces information beyond binary localization, namely a semantic class or transition, a date or temporal trajectory, a description or answer in natural language, or a region requested by a language query, and (iii) requires the verification of its output against independent reference data. Under these criteria, a binary mask alone remains conventional CD, whereas a semantic change map with from--to labels, a dated change point, and a caption tied to a visible change address different aspects of CU.}

Existing surveys cover parts of change analysis. Surveys of CD methods are organized by label availability and supervision~\cite{lei2026cdsurvey,ding2025sampleefficient,peng2025labelreview}, by data type, such as heterogeneous~\cite{saidi2024deep,jiang2024multisource,lv2022hetecd}, multitemporal image analysis~\cite{bovolo2015time} and hyperspectral change detection~\cite{liu2019review}, and VHR optical images~\cite{lv2021land}, or by architecture~\cite{wu2024unet}. Surveys of single tasks address multiclass CD~\cite{zhu2024review} and satellite image time series~\cite{zhu2017landsatreview}, and Chen et al. list the tasks from binary CD to change captioning for high-resolution images~\cite{chen2025tasktaxonomy}. Surveys of foundation models and vision--language models treat change analysis as one of several downstream tasks~\cite{weng2025vlm,xiao2025foundation,hong2026foundation,lu2025vision}, and one survey addresses vision--language models for change analysis~\cite{liu2025remote}. These reviews provide detailed coverage of individual tasks, sensing modalities, supervision regimes, and model families, but do not fully capture the broader evolution in which i) benchmarks expand from binary masks to semantic transitions, temporal processes and language-based interaction; ii) multisource CD evolves from feature comparison to correspondence modeling and spatiotemporal fusion; and iii) FMs shift CD systems from task-specific predictors toward open-vocabulary and interactive geospatial interpreters. To address this gap, this survey organizes multisource remote sensing change analysis along two complementary axes: a task axis that describes what type of change information is expected, and a methodological axis that explains how such information is extracted.

\revision{Figs.~\ref{fig:literature_statistics} and~\ref{fig:gap_matrix} summarize the current state of the literature along these two axes. Fig.~\ref{fig:literature_statistics} reports the number of Web of Science records for the four tasks from 2020 to 2025 and the method keywords matched by these records. Two observations can be made. First, BCD accounts for about 70\% of the retrieved records, and about 70\% of the BCD records match keywords related to representation learning. Second, the number of LCU records is small but increased from 4 in 2023 to 56 in 2025, and more than half of the 2025 records match keywords related to foundation models. The number of records matching these keywords also increased for BCD and MCD in the same period. Since record counts do not describe the relation among data, tasks, and methods, Fig.~\ref{fig:gap_matrix} compares the four tasks in terms of the question addressed and the output (part a), and of the data, labels, methods, benchmarks, and metrics in common use, each with a maturity level (part b). Benchmark and evaluation practices are most established for optical bi-temporal BCD, whereas the metrics for TCA and LCU are at an early stage. Evaluation practice is therefore least developed for LCU, the task with the fastest growth.}

\subsection{Contributions and Organization}

The main contributions of this survey are summarized as follows.

\begin{itemize}
    \item \revision{We summarize change understanding (CU) as the extension of CD from change localization to semantic, temporal, and language-driven interpretation, and group existing work into four task families by output: binary change maps, semantic classes or transitions, change dates and trajectories, and language descriptions or answers. More than 80 benchmark datasets, evaluation scenes, and related resources are reviewed.}
    \item \revision{We review representative methods according to four research questions: how to represent change, how to align and integrate multisource and multitemporal data, how to decompose a change task into related sub-tasks, and how to learn from limited labels.}
    \item \revision{We review how visual foundation models, vision--language models, and multimodal large language models are adapted to change localization, open-vocabulary recognition and description, and instruction-driven interpretation.}
    \item \revision{We compare evaluation measures and reference data across tasks, and point out the lack of common measures for change timing and for checking language outputs against the images.}
\end{itemize}

\revision{The rest of this survey is organized as follows. Section~\ref{sec:benchmark} reviews the four task families, their benchmarks, and their evaluation. Section~\ref{sec:related} reviews methods according to these four research questions. Section~\ref{sec:methodology} reviews foundation models and their adaptation to change analysis. Section~\ref{sec:results} discusses open challenges and future directions, and Section~\ref{sec:conclusion} concludes the survey.}

\section{From Detection to Understanding: Tasks and Benchmarks}\label{sec:benchmark}
\begin{figure*}[!t]
    \centering
    \includegraphics[width=\textwidth]{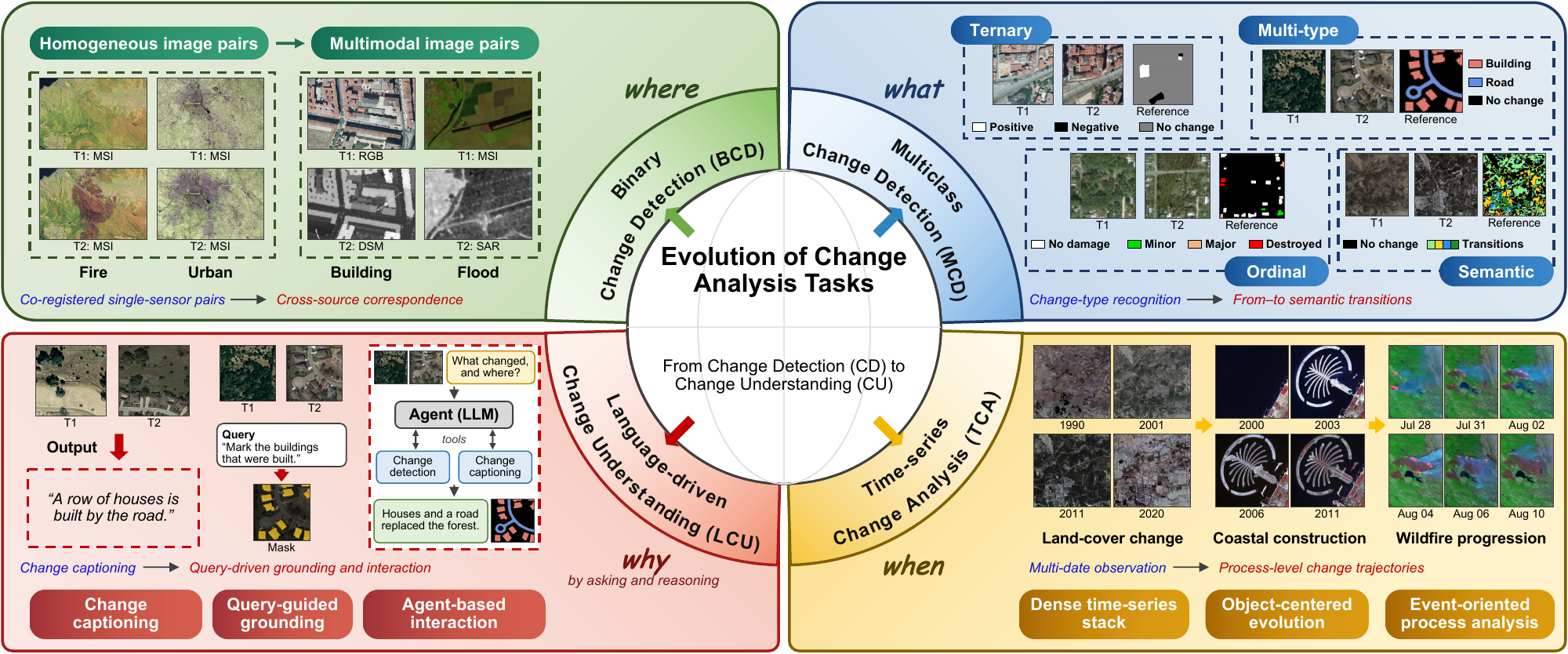}
    \caption{\revision{Taxonomy and evolution of benchmark tasks from change detection (CD) to change understanding (CU). Each panel shows representative examples of one task family and the question it addresses: where (BCD), what (MCD), when (TCA), and why, by asking and reasoning (LCU). Image sources: NASA Earth Observatory, 3DCD~\cite{thomas20233dcd}, OMBRIA~\cite{ombria}, LEVIR-MCI~\cite{liu2024changeagent}, xBD~\cite{gupta2019xbd}, Landsat-SCD~\cite{yuan2022landsatscd}, TS-SatFire~\cite{zhao2025tssatfire}, and LEVIR-CC~\cite{liu2022levircc}.}}
    \label{fig:benchmark_evolution}
\end{figure*}

\revision{According to their output, change analysis tasks are grouped into four families: binary change detection (BCD), which localizes change; multiclass change detection (MCD), which assigns a semantic category or transition; time-series change analysis (TCA), which describes the temporal evolution of change; and language-driven change understanding (LCU), which returns a description or an answer to a query. Fig.~\ref{fig:benchmark_evolution} shows representative examples of each family. For each family, the following subsections give the task formulation and the representative benchmarks (Tables~\ref{tab:bcd-benchmarks}--\ref{tab:ldcu-benchmarks}). The evaluation metrics and the open issues of the benchmarks are then discussed across the four families.}

\subsection{Binary Change Detection}

Binary change detection (BCD) is the most fundamental task in remote sensing change analysis and remains the perceptual basis of CU \cite{ding2025sampleefficient}. Given bi-temporal observations \(\mathbf{I}_1\) and \(\mathbf{I}_2\) acquired over the same area, each covering \(H\times W\) pixels, the objective is to estimate a binary map \(\mathbf{M} \in \{0,1\}^{H \times W}\) that separates changed from unchanged regions \cite{bruzzone2000difference}. In its most compact form, BCD can be written as:
\begin{equation}
\mathcal{F}_{\theta}(\mathbf{I}_1,\mathbf{I}_2)\rightarrow \mathbf{M},
\label{eq:bcd}
\end{equation}
where \(\mathcal{F}_{\theta}\) denotes a learned mapping parameterized by \(\theta\).

\revision{BCD is the most widely studied change analysis task (Fig.~\ref{fig:literature_statistics}). According to the input, BCD benchmarks are divided into homogeneous benchmarks, in which the two images are acquired by the same type of sensor, and heterogeneous benchmarks, in which they differ in sensor, platform, or data type (Table~\ref{tab:bcd-benchmarks}).}

\begin{table*}
\centering
\caption{\revision{Representative binary change detection (BCD) benchmarks. The term benchmark is used in a broad sense and includes single-pair evaluation scenes and multi-pair datasets (Pairs column); within each group, single-pair scenes are listed first. Year is the publication year of the cited reference, and Size the released image or tile dimensions.}}
\label{tab:bcd-benchmarks}
\renewcommand{\arraystretch}{1.18}
\setlength{\tabcolsep}{4.2pt}
\footnotesize
\begin{tabularx}{\textwidth}{
>{\raggedright\arraybackslash}m{3.15cm}
>{\centering\arraybackslash}m{0.80cm}
>{\raggedright\arraybackslash}m{1.80cm}
>{\raggedright\arraybackslash}m{2.00cm}
>{\centering\arraybackslash}m{1.70cm}
>{\centering\arraybackslash}m{0.95cm}
>{\raggedright\arraybackslash}m{1.55cm}
>{\raggedright\arraybackslash}m{2.55cm}
>{\centering\arraybackslash}m{0.88cm}}
\toprule
\textbf{Benchmark} & \textbf{Year} & \textbf{Modality} & \textbf{Source} & \textbf{Size (pixels)} & \textbf{Pairs} & \textbf{GSD} & \textbf{Description} & \textbf{Link} \\

\midrule
\multicolumn{9}{l}{\textit{Homogeneous SAR benchmarks}} \\

Bern~\cite{bazi2005gg}
& 2005 & SAR & ERS-2 & 301$\times$301 & 1 & -- & flood
& \href{https://github.com/summitgao/SAR_Change_Detection_CWNN/tree/master/pic}{GitHub} \\

Ottawa~\cite{gong2012nbr}
& 2012 & SAR & RS-1 & 290$\times$350 & 1 & 10 m & flood
& \href{https://github.com/summitgao/SAR_changed_Detection_Data/raw/main/Ottawa_data.zip}{GitHub} \\

San Francisco~\cite{gao2016nrelm}
& 2016 & SAR & ERS-2 & 256$\times$256 & 1 & 20 m & urban / water
& \href{https://github.com/summitgao/SAR_Change_Detection_NR_ELM/tree/master/pic}{GitHub} \\

Sulzberger~\cite{gao2019cwnn}
& 2019 & SAR & Envisat & 256$\times$256 & -- & -- & sea ice
& \href{https://github.com/summitgao/SAR_Change_Detection_CWNN/raw/master/Sulzberger_data.zip}{GitHub} \\

Yellow River (SAR)~\cite{meng2020sardataopt}
& 2020 & SAR & RS-2 & 306$\times$291, 257$\times$289, 291$\times$444, 450$\times$280 & 4 & 8 m & farmland / inland water / coastline
& \href{https://github.com/yulisun/INLPG/tree/master/datasets}{GitHub} \\

WHU-PolSAR-CD~\cite{whupolsar2026}
& 2026 & PolSAR & UAVSAR & 128$\times$128 & 2,468 & $\approx$5--7 m & land cover & \href{https://github.com/er134/WHU-PolSAR-CD}{GitHub} \\
\midrule
\multicolumn{9}{l}{\textit{Homogeneous optical benchmarks}} \\

WHU-CD~\cite{ji2019whu}
& 2019 & RGB & Aerial & 32507$\times$15354 & 1 & 0.2 m & building & \href{https://gpcv.whu.edu.cn/data/building_dataset.html}{Website} \\

SZTAKI~\cite{sztaki}
& 2009 & RGB & Aerial & 952$\times$640 & 13 & 1.5 m & land cover & \href{http://web.eee.sztaki.hu/remotesensing/airchange_benchmark.html}{Website} \\

CDD~\cite{lebedev2018cdd}
& 2018 & RGB & GE & 256$\times$256 & 16,000 & 0.03--1 m & season-varying & \href{https://zenodo.org/records/13290067}{Zenodo} \\

OSCD~\cite{daudt2018oscd}
& 2018 & MSI & S2 & $\approx$600$\times$600 & 24 & 10/20/60 m & urban & \href{https://rcdaudt.github.io/oscd/}{Website} \\

DSIFN-CD~\cite{zhang2020ifn}
& 2020 & RGB & GE & 512$\times$512 & 3,988 & 2 m & urban & \href{https://opendatalab.com/OpenDataLab/DSIFN-CD}{ODL} \\

LEVIR-CD~\cite{chen2020levir}
& 2020 & RGB & GE & 1024$\times$1024 & 637 & 0.5 m & building & \href{https://justchenhao.github.io/LEVIR/}{Website} \\

LEVIR-CD+ \cite{shen2021s2looking}
& 2021 & RGB & GE & 1024$\times$1024 & 985 & 0.5 m & building & \href{https://justchenhao.github.io/LEVIR/}{Website} \\

GZ-CD~\cite{peng2020semicdnet}
& 2021 & RGB & GE & $\leq$4936$\times$5224 & 19 & 0.55 m & building change & \href{https://github.com/daifeng2016/Change-Detection-Dataset-for-High-Resolution-Satellite-Imagery}{GitHub} \\

S2Looking~\cite{shen2021s2looking}
& 2021 & RGB & GF, SV, BJ-2 & 1024$\times$1024 & 5,000 & 0.5--0.8 m & building / rural & \href{https://github.com/S2Looking/Dataset}{GitHub} \\

SYSU-CD~\cite{shi2022sysu}
& 2022 & RGB & Aerial & 256$\times$256 & 20,000 & 0.5 m & urban / suburban & \href{https://github.com/liumency/SYSU-CD}{GitHub} \\

CLCD~\cite{liu2022mscanet}
& 2022 & RGB & GF-2 & 512$\times$512 & 600 & 0.5--2 m & cropland & \href{https://github.com/liumency/CropLand-CD}{GitHub} \\

HRCUS-CD~\cite{hrcuscd}
& 2023 & RGB & -- & 256$\times$256 & 11,388 & 0.5 m & building & \href{https://github.com/zjd1836/AERNet}{GitHub} \\

EGY-BCD~\cite{holail2024egybcd}
& 2023 & RGB & GE & 256$\times$256 & 6,091 & 0.25 m & building & \href{https://github.com/oshholail/EGY-BCD}{GitHub} \\

GVLM-CD~\cite{gvlmcd}
& 2023 & RGB & GE & variable & 17 & 0.59 m & landslide & \href{https://github.com/zxk688/GVLM}{GitHub} \\

MineNetCD~\cite{minenetcd}
& 2024 & RGB & GE & 256$\times$256 & 71,711 & 1.2 m & mine & \href{https://github.com/AI4RS/MineNetCD}{GitHub} \\

TUE-CD~\cite{tuecd}
& 2024 & RGB & WV-2 & 256$\times$256 & 1,656 & -- & building & \href{https://github.com/RSMagneto/MSI-Net}{GitHub} \\

Hi-CNA~\cite{hicna}
& 2024 & MSI & GF-2 & 512$\times$512 & 6,797 & 0.8 m & cropland & \href{https://rsidea.whu.edu.cn/Hi-CNA_dataset.htm}{Website} \\

MSRS-CD~\cite{msrscd}
& 2025 & RGB & -- & 1024$\times$1024 & 842 & 0.5 m & urban & \href{https://github.com/bobo59/MSRSCD}{GitHub} \\

JL1-CD~\cite{jl1cd}
& 2026 & RGB & JL1 & 512$\times$512 & 5,000 & 0.5--0.75 m & land-cover & \href{https://github.com/circleLZY/JL1-CD}{GitHub} \\

\bottomrule
\end{tabularx}
\end{table*}

\begin{table*}[!t]
\centering
\renewcommand{\arraystretch}{1.18}
\setlength{\tabcolsep}{4.2pt}
\footnotesize
{\footnotesize TABLE~\ref{tab:bcd-benchmarks}\\ \textsc{(Continued)}\par}
\vspace{4pt}
\begin{tabularx}{\textwidth}{
>{\raggedright\arraybackslash}m{3.15cm}
>{\centering\arraybackslash}m{0.80cm}
>{\raggedright\arraybackslash}m{1.80cm}
>{\raggedright\arraybackslash}m{2.00cm}
>{\centering\arraybackslash}m{1.70cm}
>{\centering\arraybackslash}m{0.95cm}
>{\raggedright\arraybackslash}m{1.55cm}
>{\raggedright\arraybackslash}m{2.55cm}
>{\centering\arraybackslash}m{0.88cm}}
\toprule
\textbf{Benchmark} & \textbf{Year} & \textbf{Modality} & \textbf{Source} & \textbf{Size (pixels)} & \textbf{Pairs} & \textbf{GSD} & \textbf{Description} & \textbf{Link} \\
\midrule
\multicolumn{9}{l}{\textit{Heterogeneous benchmarks (cross-sensor, cross-platform, and cross-modal)}} \\

Texas~\cite{volpi2015spectral}
& 2015 & MSI - MSI & L5 - ALI & 808$\times$1534 & 1 & 30 m & fire / wildland--urban & \href{https://zenodo.org/records/8046719}{Zenodo} \\

Shuguang~\cite{gong2016coupled}
& 2016 & SAR - RGB & RS-2 - GE & -- & 1 & 8 m & land use & \href{https://github.com/yulisun/INLPG/tree/master/datasets}{GitHub} \\

Sardinia \cite{gong2016coupled}
& 2016 & NIR - RGB & L5 - GE & 412$\times$300 & 1 & 30 m & lake & \href{https://github.com/yulisun/INLPG/tree/master/datasets}{GitHub} \\

California~\cite{lupp2019california}
& 2019 & MSI - SAR & L8 - S1A & 2000$\times$3500 & 1 & 15 m & flood & \href{https://sites.google.com/view/luppino/data}{Website} \\

Yellow River (Het.)~\cite{ma2019change}
& 2019 & SAR - RGB & RS-2 - GE & 291$\times$343 & 1 & 8 m & flood & \href{https://github.com/yulisun/INLPG/tree/master/datasets}{GitHub} \\

Gloucester I~\cite{touati2020multimodal}
& 2020 & RGB - SAR & QB-2 - TSX & 2325$\times$4135 & 1 & 0.65 m & flood & \href{https://github.com/lixinghua5540/MTCDN/tree/master/data}{GitHub} \\

Gloucester II~\cite{MignotteGRS20}
& 2020 & MSI - Index & SPOT - NDVI & 554$\times$990 & 1 & $\approx$25 m & flood & \href{https://www.iro.umontreal.ca/~mignotte/ResearchMaterial/FPMSMCD-SourceCode/ProgFPMSMCD.tar.gz}{Website} \\

Toulouse-1~\cite{touati2020multimodal}
& 2020 & SAR - RGB & TSX - PL & 4404$\times$2604 & 1 & 2 m & construction & \href{https://zenodo.org/records/8269855}{Zenodo} \\

Toulouse-2~\cite{touati2020multimodal}
& 2020 & RGB - RGB & PL - WV-2 & 2000$\times$2000 & 1 & 0.52 m & construction & \href{https://zenodo.org/records/8269855}{Zenodo} \\

Island Town~\cite{MignotteGRS20}
& 2020 & SAR - RGB & RS-2 - GE & 415$\times$403 & 1 & 8 m & urban & \href{https://zenodo.org/records/8269855}{Zenodo} \\

Wuhan~\cite{zhang2022damscdnet}
& 2022 & RGB - SAR & S2 - CSK & 11216$\times$13693 & 1 & 10 m / 3 m & urban & \href{https://github.com/GeoZcx/A-Domain-Adaption-Neural-Network-for-Change-Detection-with-Heterogeneous-Optical-and-SAR-Remote-Sens/tree/main/data}{GitHub} \\

HTCD~\cite{shao2021sunet}
& 2021 & RGB - RGB & GE - OAM & 256$\times$256 / 2048$\times$2048 & 3,772 & 0.6 / 0.075 m & urban & \href{https://github.com/ShaoRuizhe/SUNet-change_detection}{GitHub} \\

MultiModalOSCD~\cite{multimodaloscd}
& 2021 & SAR, MSI & S1, S2 & $\approx$600$\times$600 & 24 & 10/20/60 m & urban & \href{https://mediatum.ub.tum.de/1619966}{Website} \\

Ombria~\cite{ombria}
& 2022 & SAR, MSI & S1, S2 & 256$\times$256 & 844 & 10 m & flood & \href{https://github.com/geodrak/OMBRIA}{GitHub} \\

CAU-Flood~\cite{cauflood}
& 2023 & MSI - SAR & S2 - S1 & 256$\times$256 & 18,302 & 10 m & flood & \href{https://github.com/CAU-HE/CMCDNet}{GitHub} \\

EVLab-CMCD~\cite{evlabcmcd}
& 2024 & Map - RGB & -- & 512$\times$512 & 5,622 & 0.8 m & land use / map update & \href{https://github.com/whudk/EVLab-CMCD}{GitHub} \\

MUMUCD~\cite{serva2025mumucd}
& 2025 & HSI, MSI, SAR & PRISMA, S2, S1 & 1536$\times$1536 & 70 & 10 m & global / land cover & \href{https://zenodo.org/records/10674011}{Zenodo} \\

GF-HCD \cite{song2026wavehfg}
& 2026 & MSI - SAR & GF-7 - GF-3 & 256$\times$256 & 1,375 & -- & land cover / urban & \href{https://github.com/songxy9037/WaveHFG}{GitHub} \\

3DCD~\cite{thomas20233dcd}
& 2022 & RGB, DSM & Aerial - Aerial & -- & 472 & -- & 2D/3D urban & \href{https://github.com/VMarsocci/3DCD/}{GitHub} \\

SMARS~\cite{reyes2023smars}
& 2023 & RGB + DSM & Sim - Sim & 5600$\times$5600 / 4500$\times$3560 & 4 scene pairs & 0.3 / 0.5 m & 2D/3D urban & \href{https://www.dlr.de/en/eoc/about-us/remote-sensing-technology-institute/photogrammetry-and-image-analysis/public-datasets/smars}{Website} \\

Hi-BCD~\cite{liu2024multitask}
& 2024 & DSM - RGB & Aerial - Aerial & 1000$\times$1000 & 1,500 & 0.25 m & 2D/3D urban & \href{https://github.com/HATFormer/MMCD}{GitHub} \\

\bottomrule
\end{tabularx}

\vspace{2pt}
\begin{minipage}{\textwidth}
\scriptsize
Abbreviations: MSI = multispectral; HSI = hyperspectral; SAR = synthetic aperture radar; RGB = red--green--blue; NIR = near-infrared; DSM = digital surface model; NDVI = normalized difference vegetation index; GSD = ground sampling distance; Het. = heterogeneous SAR--optical pair; Sim = simulated data; GE = Google Earth; OAM = OpenAerialMap; S1/S2 = Sentinel-1/2; S1A = Sentinel-1A; GF = GaoFen; SV = SuperView; BJ-2 = Beijing-2; WV-2 = WorldView-2; JL1 = Jilin-1; QB-2 = QuickBird-2; PL = Pléiades; CSK = COSMO-SkyMed; TSX = TerraSAR-X; RS-1/RS-2 = RADARSAT-1/2; L5 = Landsat-5 TM; L8 = Landsat-8; ALI = EO-1 Advanced Land Imager.
\end{minipage}

\end{table*}

Homogeneous BCD has mainly evolved in optical and SAR settings.
SAR BCD has an early methodological history, but its public benchmark base remains smaller and consists mainly of single-pair scenes. As shown in Table~\ref{tab:bcd-benchmarks}, classic SAR scenes such as Bern~\cite{bazi2005gg}, Ottawa~\cite{gong2012nbr}, and Yellow River~\cite{meng2020sardataopt} have been repeatedly used for disaster and land-cover change evaluation.
Optical BCD has become a well-established supervised setting, especially for high-resolution bi-temporal image pairs with relatively accurate geometric registration~\cite{cheng2024cdreview}. Widely used optical benchmarks include CDD~\cite{lebedev2018cdd}, WHU-CD~\cite{ji2019whu}, LEVIR-CD~\cite{chen2020levir} and LEVIR-CD+, SYSU-CD~\cite{shi2022sysu}, and S2Looking~\cite{shen2021s2looking}.
Although optical and SAR BCD share the same binary objective, extracting true changes from SAR imagery requires separating them from speckle noise and backscatter variations induced by acquisition geometry or temporal decorrelation.

\revision{Heterogeneous BCD requires separating temporal changes from differences in sensor response, spatial resolution, and viewing geometry, as in RGB--SAR, RGB--DSM, and satellite--UAV image pairs~\cite{xiao2022cacd,liu2024multitask,shao2021sunet}.
Early studies relied on a few single cross-sensor image pairs, such as the California, Shuguang, and Sardinia datasets~\cite{xiao2022cacd}.}

\revision{More recent benchmarks cover a wider range of modality combinations. HTCD introduced satellite--UAV heterogeneous BCD, with differences in scale and viewpoint and with weak alignment between the two platforms~\cite{shao2021sunet}. SMARS provides simulated bi-temporal RGB orthophotos, DSMs, and building change labels~\cite{reyes2023smars}. Hi-BCD pairs DSMs with aerial imagery and so adds height information to binary change analysis~\cite{liu2024multitask}. MUMUCD combines hyperspectral, multispectral, and SAR images of 70 globally distributed sites~\cite{serva2025mumucd}, and GF-HCD pairs Gaofen-7 optical images with Gaofen-3 SAR images for land-cover, building, and road changes~\cite{song2026wavehfg}. Compared with the early single image pairs, these benchmarks cover more sensor combinations, and most of them provide enough samples for supervised training.}

\revision{The main characteristics of the BCD benchmarks in Table~\ref{tab:bcd-benchmarks} are summarized below:}
\begin{itemize}
    \item \revision{Homogeneous benchmarks are dominated by high-resolution optical imagery, while SAR resources range from classical single-pair scenes to larger collections such as WHU-PolSAR-CD.}
    \item \revision{Heterogeneous benchmarks extend evaluation to cross-sensor, cross-platform, and optical--DSM pairs, making spatial correspondence and cross-source comparability central requirements.}
    \item \revision{Application coverage has expanded from land-cover and building change to disaster response and 2D--3D structural change.}
\end{itemize}

\subsection{Multiclass Change Detection}

\begin{table*}[t]
\centering
\caption{\revision{Representative multiclass change detection (MCD) benchmarks. Year is the publication year of the cited reference.}}
\label{tab:mcd-benchmarks}
\renewcommand{\arraystretch}{1.18}
\setlength{\tabcolsep}{4.4pt}
\footnotesize
\begin{tabularx}{\textwidth}{
>{\raggedright\arraybackslash}m{2.88cm}
>{\centering\arraybackslash}m{0.80cm}
>{\raggedright\arraybackslash}m{1.40cm}
>{\centering\arraybackslash}m{1.65cm}
>{\centering\arraybackslash}m{1.15cm}
>{\raggedright\arraybackslash}m{1.25cm}
>{\raggedright\arraybackslash}X
>{\centering\arraybackslash}m{0.95cm}}
\toprule
\textbf{Benchmark} & \textbf{Year} & \textbf{Modality} & \textbf{Size (pixels)} & \textbf{Pairs} & \textbf{GSD} & \textbf{Description} & \textbf{Link} \\
\midrule

\multicolumn{8}{l}{\textit{Single-pair multispectral / hyperspectral multiclass change scenes}} \\

Taizhou~\cite{du2019taizhou}
& 2016 & MSI & 400$\times$400 & 1 & 30 m & urban / soil / water multiclass changes & \href{https://github.com/ChenHongruixuan/ChangeDetectionRepository/tree/master/Dataset/Landsat/Taizhou}{GitHub} \\

Yancheng~\cite{liu2017yancheng}
& 2017 & HSI & 220$\times$430 & 1 & 30 m & vegetation / soil / water multiclass changes & \href{https://github.com/SicongLiuRS/Hyperspectral-Change-Detection-Dataset-Wetland-Area}{GitHub} \\

USA~\cite{liu2017yancheng}
& 2017 & HSI & 180$\times$225 & 1 & 30 m & agricultural multiclass changes & \href{https://github.com/SicongLiuRS/Hyperspectral-Change-Detection-Dataset-Irrigated-Agricultural-Area}{GitHub} \\

\midrule
\multicolumn{8}{l}{\textit{Mainstream semantic change detection benchmarks}} \\

HRSCD~\cite{daudt2019hrscd}
& 2019 & RGB & 10000$\times$10000 & 291 & 0.5 m & land cover / large-scale semantics & \href{https://rcdaudt.github.io/hrscd/}{Website} \\

SECOND~\cite{yang2021second}
& 2022 & RGB & 512$\times$512 & 4,662 & -- & land cover / from-to semantics & \href{https://captain-whu.github.io/SCD/}{Website} \\

Hi-UCD~\cite{tian2022hiucd}
& 2022 & RGB & 512$\times$\allowbreak 512 & 40,800 & 0.1 m & urban / fine-grained semantics & \href{https://rsidea.whu.edu.cn/Hi-UCD_dataset.htm}{Website} \\

Landsat-SCD~\cite{yuan2022landsatscd}
& 2022 & RGB & 416$\times$416 & 8,468 & 30 m & land cover / long-span semantics & \href{https://figshare.com/articles/figure/Landsat-SCD_dataset_zip/19946135}{Figshare} \\

CNAM-CD~\cite{cnamcd}
& 2023 & RGB & 512$\times$512 & 2,503 & 0.5 m & land cover / urban multiclass change & \href{https://github.com/Silvestezhou/CNAM-CD}{GitHub} \\

WUSU~\cite{wusu}
& 2023 & MSI & 6358$\times$6382 / 7025$\times$5500 & 2 areas & 1 m & urban semantics / three dates & \href{https://rsidea.whu.edu.cn/resource_wusu_sharing.htm}{Website} \\

CropSCD~\cite{cropscd}
& 2024 & -- & 512$\times$512 & 4,141 & 0.5--2 m & cropland / semantic transitions & \href{https://github.com/lsmlyn/CropSCD}{GitHub} \\

HRMS-SCD~\cite{guo2025hrmsscd}
& 2025 & -- & 512$\times$512 & 11,587 & 1 m & land cover / multi-scene semantics & \href{https://github.com/17x-osborn/HRMS-SCD}{GitHub} \\

\midrule
\multicolumn{8}{l}{\textit{Ordinal / disaster-oriented multiclass change benchmarks}} \\

xBD~\cite{gupta2019xbd}
& 2019 & RGB & 1024$\times$1024 & 11,034 & $<0.8$ m (target) & building damage across disaster events & \href{https://xview2.org/dataset}{Website} \\

BRIGHT~\cite{chen2025bright}
& 2025 & RGB - SAR & 1024$\times$1024 & 4,246 & 0.3--1 m & all-weather building damage assessment & \href{https://doi.org/10.5281/zenodo.14619797}{Zenodo} \\

\bottomrule
\end{tabularx}
\end{table*}
\revision{A binary change map shows where a change occurred but not what changed. Multiclass change detection (MCD) addresses this limitation. Given bi-temporal observations \(\mathbf{I}_1\) and \(\mathbf{I}_2\) over the same area, MCD distinguishes change categories, semantic transitions, or ordered severity levels beyond the binary changed/unchanged classification.}

In a general form, MCD can be written as:
\begin{equation}
\mathcal{F}_{\theta}(\mathbf{I}_1,\mathbf{I}_2)
\rightarrow \mathbf{Z},
\label{eq:mcd}
\end{equation}
where \(\mathbf{Z}\) is a multiclass change representation. According to the form of \(\mathbf{Z}\), four task variants are distinguished: ternary change detection (TCD), multi-type change detection (MTCD), semantic change detection (SCD), and ordinal change detection (OCD).

\subsubsection{Ternary Change Detection} TCD aims to further distinguish positive and negative changes, yielding
\begin{equation}
\mathbf{Z}_{\mathrm{TCD}}
\in \{-1,0,+1\}^{H\times W},
\label{eq:tcd}
\end{equation}
where \(-1\), \(0\), and \(+1\) denote negative change, unchanged, and positive change, respectively \cite{bazi2006logratio,zhu2024review}. Although this formulation introduced directional awareness into change analysis, it did not evolve into a major benchmark track and has remained relatively limited in scope.

\subsubsection{Multi-Type Change Detection} A broader multiclass formulation is MTCD, where changed regions are assigned to predefined change categories,
\begin{equation}
\mathbf{Z}_{\mathrm{MTCD}}
\in \{0,1,\dots,K\}^{H\times W},
\label{eq:mtcd}
\end{equation}
with \(0\) denoting unchanged regions and \(1,\dots,K\) denoting different change types.

Earlier formulations were closely related to change-vector analysis (CVA) and polar CVA,
in which multiple change patterns could be distinguished without requiring
a complete \emph{from--to} semantic description%
~\cite{bovolo2012c2va,bovolo2007theoretical,liu2014hscva,liu2015s2cva}.
MTCD also has roots in land-cover transition
modeling~\cite{bruzzone1997iterative}, which explicitly represents
transitions between land-cover classes.

\subsubsection{Semantic Change Detection} SCD provides a more structured formulation by explicitly modeling the semantic state at each time and the transition between them. A common representation is:
\begin{equation}
\mathbf{Z}_{\mathrm{SCD}}
= (\mathbf{Y}_1,\mathbf{Y}_2,\mathbf{M}),\quad \mathbf{Y}_t\in\{1,\dots,C\}^{H\times W},
\label{eq:scd}
\end{equation}
where \(\mathbf{Y}_1\) and \(\mathbf{Y}_2\) are semantic maps at the two times over \(C\) land-cover classes and \(\mathbf{M}\) is a derived semantic change representation, such as a binary change mask or a transition map \cite{daudt2019hrscd,yang2021second}. Under this formulation, SCD does not merely assign a multiclass label to changed regions, but resolves \emph{from-to} category evolution over time. This provides more detailed semantic information about land-cover changes \cite{ding2022bisrnet}.

\begin{table*}[t]
\centering
\caption{\revision{Representative time-series change analysis (TCA) benchmarks. Year is the publication year of the cited reference. Mul = multisource variables; Aux = auxiliary variables; Meteo = meteorological variables; EO = Earth observation.}}
\label{tab:mtcd-datasets}
\renewcommand{\arraystretch}{1.15}
\setlength{\tabcolsep}{2.6pt}
\footnotesize
\begin{tabular}{p{3.70cm} p{0.70cm} p{1.60cm} p{1.95cm} p{2.30cm} p{1.05cm} p{1.75cm} p{2.25cm} p{1.00cm}}
\toprule
\textbf{Benchmark} & \textbf{Year} & \textbf{Modality} & \textbf{Size (pixels)} & \textbf{Images} & \textbf{GSD} & \textbf{Temporal} & \textbf{Description} & \textbf{Link} \\
\midrule

\multicolumn{9}{l}{\textit{Native or near-native time-series change benchmarks}} \\

MUDS / SpaceNet 7~\cite{vanetten2021muds} & 2021 & RGB & 1024$\times$1024 & 2,389 frames & 4 m & monthly & building tracking & \href{https://spacenet.ai/sn7-challenge/}{Website} \\

DynamicEarthNet~\cite{toker2022dynamicearthnet} & 2022 & MSI & 1024$\times$1024 & 54,750 & 3 m & daily & semantic dynamics & \href{https://github.com/aysim/dynnet}{GitHub} \\

TS-SatFire~\cite{zhao2025tssatfire} & 2025 & MSI + Aux & event regions & 3,552 (179 events) & 375 m & lifecycle & fire monitoring and prediction & \href{https://www.kaggle.com/datasets/z789456sx/ts-satfire}{Kaggle} \\

\midrule
\multicolumn{9}{l}{\textit{Related forecasting and process datasets}} \\

EarthNet2021~\cite{earthnet2021} & 2021 & MSI + Meteo & 128$\times$128 & $>$32,000 minicubes & 20 m & 30 frames & EO forecasting & \href{https://www.earthnet.tech/}{Website} \\

NextDayWildfireSpread~\cite{nextdaywildfirespread} & 2022 & Mul & 64$\times$64 & 18,545 & 1 km & next-day & fire spread & \href{https://www.kaggle.com/datasets/fantineh/next-day-wildfire-spread}{Kaggle} \\

WildfireSpreadTS \cite{wildfirespreadts} & 2023 & Mul & variable & 13,607 (607 events) & 375 m & daily & fire spread & \href{https://zenodo.org/records/8006177}{Zenodo} \\

Mesogeos~\cite{mesogeos} & 2023 & Mul & 4714$\times$1753 grid & 6,026 daily slices & 1 km & 2006--2022 & fire processes & \href{https://github.com/Orion-AI-Lab/mesogeos\#data-repository}{GitHub} \\

\bottomrule
\end{tabular}
\end{table*}

\subsubsection{Ordinal Change Detection} OCD encodes ordered impact levels rather than generic semantic transitions. In disaster-oriented settings, OCD is often defined as:
\begin{equation}
\mathbf{Z}_{\mathrm{OCD}}
\in \{0,1,\dots,L\}^{H\times W},
\label{eq:ocd}
\end{equation}
where the labels correspond to ordinal damage categories such as no damage, minor damage, major damage, or destroyed~\cite{gupta2019xbd}. Compared to SCD, OCD focuses more on the severity of category changes in a specific application domain.

TCD extends BCD by introducing directional differentiation. MTCD separates multiple change categories without necessarily resolving full semantic transitions. SCD explicitly models category states before and after change. OCD further emphasizes ordered impact levels and operational significance.
The main characteristics of the MCD benchmarks in Table~\ref{tab:mcd-benchmarks} are summarized below:

\begin{itemize}
    \item \revision{Early studies evaluated multiclass change detection on individual multispectral and hyperspectral image pairs, including Taizhou~\cite{du2019taizhou} and Yancheng~\cite{liu2017yancheng}.}
    \item HRSCD~\cite{daudt2019hrscd} introduced a large-scale high-resolution benchmark with semantic annotations and binary change labels, and SECOND~\cite{yang2021second} explicitly supported \emph{from-to} semantic reasoning and introduced evaluation metrics (e.g., Separated Kappa) to reduce the dominance of the unchanged class.
    \item Subsequent datasets broadened the scope of semantic change analysis, from ultra-high-resolution urban change (Hi-UCD~\cite{tian2022hiucd}) and medium-resolution land-cover transitions (Landsat-SCD~\cite{yuan2022landsatscd}) to greater scene diversity and application specificity (HRMS-SCD~\cite{guo2025hrmsscd} and CropSCD~\cite{cropscd}).
    \item Ordinal and disaster-oriented benchmarks form another branch. xBD established large-scale optical building damage assessment by providing pre-event and post-event imagery, building footprints, and ordinal damage labels across multiple disaster events~\cite{gupta2019xbd}. BRIGHT extends this setting to multimodal and all-weather damage assessment~\cite{chen2025bright}.
\end{itemize}

\subsection{Time-series Change Analysis}

\revision{Many surface changes develop over months or years and cannot be described by one before--after comparison. Bi-temporal images can detect an abrupt disturbance such as a wildfire, whereas a longer sequence is needed to follow post-fire vegetation recovery or gradual forest degradation. Time-series analysis describes these processes by the timing, magnitude, and duration of disturbance and recovery~\cite{hermosilla2026c2c}.}

Given an observation sequence over the same area,
\begin{equation}
\mathbf{I}_{1:T}
=
\left\{\mathbf{I}_1,\mathbf{I}_2,\ldots,\mathbf{I}_T\right\},
\label{eq:multitemporal_sequence}
\end{equation}
the goal extends beyond detecting whether change occurred between two dates to estimating its location, timing, persistence, semantic evolution, and possible event progression.
In a general form, time-series change analysis can be written as:
\begin{equation}
\mathcal{F}_{\theta}(\mathbf{I}_{1:T})
\rightarrow
\left\{
\mathbf{M},
\mathbf{Y}_{1:T},
\tau_{1:K},
\mathbf{O}_{1:T},
\mathbf{S}_{1:T},
\hat{\mathbf{I}}_{T+1:T+h}
\right\},
\label{eq:multitemporal_analysis}
\end{equation}
where \(\mathbf{M}\) denotes a change representation, \(\mathbf{Y}_{1:T}\) a sequence of semantic states, \(\tau_{1:K}\) detected change points or event times, \(\mathbf{O}_{1:T}\) object trajectories or identities, \(\mathbf{S}_{1:T}\) event-stage labels, and \(\hat{\mathbf{I}}_{T+1:T+h}\) future states or observations. Different TCA formulations estimate different subsets of these outputs, and forecasting resources are distinguished from benchmarks that directly evaluate observed change. With an ordered sequence, change can be characterized as abrupt or gradual and as persistent or transient within the observation period.

Previously, sequence behavior was often approximated by applying bi-temporal labels repeatedly. Recent benchmarks provide both temporal depth and structured supervision. The main characteristics of the TCA benchmarks in Table~\ref{tab:mtcd-datasets} are summarized below:
\begin{itemize}
    \item Dense semantic monitoring, represented by DynamicEarthNet, couples daily satellite observations with monthly semantic labels and supports temporally extended semantic change analysis~\cite{toker2022dynamicearthnet}.
    \item Object-centered analysis of urban evolution, represented by MUDS, provides building footprint annotations with temporally consistent instance identifiers, so that construction and demolition are represented as object lifecycle events~\cite{vanetten2021muds}.
    \item \revision{Event-oriented analysis, represented by TS-SatFire and related wildfire time-series datasets, covers active fire detection, daily burned-area mapping, and prediction of fire progression~\cite{zhao2025tssatfire}.}
\end{itemize}

\subsection{Language-driven Change Understanding}

\begin{table*}[t]
\centering
\caption{\revision{Representative LCU benchmarks and related Earth observation resources. Year is the publication year of the cited reference. Text role states how language enters the benchmark: as the scored output, as a query, or in multi-turn interaction.}}
\label{tab:ldcu-benchmarks}
\renewcommand{\arraystretch}{1.16}
\setlength{\tabcolsep}{4.0pt}
\footnotesize
\begin{tabularx}{\textwidth}{
>{\raggedright\arraybackslash}m{3.30cm}
>{\centering\arraybackslash}m{0.75cm}
>{\raggedright\arraybackslash}m{1.45cm}
>{\raggedright\arraybackslash}m{1.78cm}
>{\raggedright\arraybackslash}m{4.68cm}
>{\raggedright\arraybackslash}m{3.35cm}
>{\centering\arraybackslash}m{0.8cm}}
\toprule
\textbf{Benchmark} & \textbf{Year} & \textbf{Mod.} & \textbf{Text role} & \textbf{Scale / coverage} & \textbf{Description} & \textbf{Link} \\
\midrule

\multicolumn{7}{l}{\textit{Change description and captioning benchmarks}} \\

LEVIR-CC~\cite{liu2022levircc}
& 2022 & RGB
& output
& 10,077 pairs; 50,385 captions
& urban captioning
& \href{https://github.com/Chen-Yang-Liu/LEVIR-CC-Dataset}{GitHub} \\

MOSAIC-SEN2-CC~\cite{tuzlupinar2025mosaic}
& 2025 & MSI
& output
& 5,232 pairs; 26,160 captions
& multispectral captioning
& \href{https://github.com/ChangeCapsInRS/MOSAIC-SEN2-CC}{GitHub} \\

RSCC~\cite{chen2025rscc}
& 2025 & RGB
& output
& 62,351 pairs; 31 events
& disaster captioning
& \href{https://github.com/Bili-Sakura/RSCC}{GitHub} \\

SECOND-CC~\cite{karaca2025secondcc}
& 2025 & RGB
& output
& 6,041 pairs; 30,205 captions
& semantic-assisted captioning
& \href{https://github.com/ChangeCapsInRS/SecondCC}{GitHub} \\

\midrule
\multicolumn{7}{l}{\textit{Joint change detection and description benchmarks}} \\

LEVIR-MCI~\cite{liu2024changeagent}
& 2024 & RGB
& caption + mask
& 10,077 pairs; 50,385 captions
& building and road change masks
& \href{https://github.com/Chen-Yang-Liu/Change-Agent}{GitHub} \\

LEVIR-CDC~\cite{shi2024ctmtnet}
& 2024 & RGB
& caption + mask
& 10,077 pairs; 50,385 captions
& building change masks
& \href{https://huggingface.co/datasets/hygge10111/RS-CDC}{Page} \\

WHU-CDC~\cite{shi2024ctmtnet}
& 2024 & RGB
& caption + mask
& 7,434 pairs; 37,170 captions
& urban change captioning
& \href{https://huggingface.co/datasets/hygge10111/RS-CDC}{Page} \\

\midrule
\multicolumn{7}{l}{\textit{Query-conditioned question answering and grounding benchmarks}} \\

CDVQA~\cite{yuan2022cdvqa}
& 2022 & RGB
& query
& 2,968 pairs; $>$122k QA pairs
& change QA
& \href{https://github.com/YZHJessica/CDVQA}{GitHub} \\

QAG-360K~\cite{li2024vista}
& 2024 & RGB
& query + mask
& 6,810 pairs; $>$360k QA-mask triplets
& QA-grounding
& \href{https://github.com/like413/VisTA}{GitHub} \\

RSRCC~\cite{kazoom2026rsrcc}
& 2026 & RGB
& regional QA
& 126k questions
& local change comprehension
& \href{https://huggingface.co/datasets/google/RSRCC}{Data} \\

\midrule
\multicolumn{7}{l}{\textit{Change-focused instruction-following benchmarks}} \\

ChangeChat~\cite{deng2025changechat}
& 2025 & RGB
& interactive
& 6,815 base pairs; 87,195 instructions
& interactive change analysis
& \href{https://github.com/hanlinwu/ChangeChat}{GitHub} \\

ChangeIMTI~\cite{xue2026changeimti}
& 2026 & RGB
& interactive
& 89,628 samples
& multi-task change dialogue
& \href{https://github.com/Quan-zzx/ChangeVG}{GitHub} \\

\midrule
\multicolumn{7}{l}{\textit{Broader temporal Earth observation and disaster resources}} \\

TEOChatlas~\cite{irvin2025teochat}
& 2025 & Mixed EO
& interactive
& 245,210 temporal; 554,071 examples
& temporal EO assistance
& \href{https://huggingface.co/datasets/jirvin16/TEOChatlas}{Page} \\

DVL-Suite~\cite{xuan2025dynamicvl}
& 2025 & RGB
& interactive
& 14,871 images; 2,193 scenes; 42 cities
& urban dynamics
& \href{https://github.com/weihao1115/dynamicvl}{GitHub} \\

DisasterM3~\cite{wang2026disasterm3}
& 2025 & RGB - RGB/SAR
& interactive
& 26,988 images; 123k instructions
& disaster reasoning; 36 events
& \href{https://github.com/Junjue-Wang/DisasterM3}{GitHub} \\

MONITRS~\cite{revankar2025monitrs}
& 2025 & S2 RGB
& caption + QA
& 9,996 events; 54,504 LLM-generated QA pairs
& news-based monitoring
& \href{https://huggingface.co/datasets/ShreelekhaR/MONITRS}{Data} \\

\bottomrule
\end{tabularx}
\end{table*}

\revision{Language-driven change understanding (LCU) returns a description or an answer in natural language, or a region requested by a language query. Given an observation sequence \(\mathbf{I}_{1:T}\) and an optional query \(\mathbf{q}\), an LCU task can be written as}
{\revisioncolor
\begin{equation}
\mathcal{F}_{\theta}(\mathbf{I}_{1:T},\mathbf{q})
\longrightarrow (y,\mathbf{m},\mathbf{r}),
\qquad T\geq 2.
\label{eq:lcu}
\end{equation}
}
\revision{where \(T=2\) is the bi-temporal case, \(y\) is a caption or answer, \(\mathbf{m}\) is a region tied to a date or time interval, and \(\mathbf{r}\) is a structured or interactive response. Each benchmark evaluates a subset of these outputs.}

\revision{According to the role of language, LCU benchmarks are divided into change captioning~\cite{liu2022levircc,karaca2025secondcc}, joint change detection and description~\cite{liu2024changeagent,shi2024ctmtnet}, change question answering (QA) and grounding~\cite{yuan2022cdvqa,li2024vista}, and instruction-following analysis of bi-temporal images~\cite{deng2025changechat,xue2026changeimti} (Table~\ref{tab:ldcu-benchmarks}). A task is LCU only when language is part of what is evaluated: as a scored caption or answer, or as a query or instruction whose content determines the requested result, which may be text, a mask, or both. Models that use text only during training or only to name fixed classes remain BCD or MCD models. Query-conditioned change masks, as in Change-LISA and referring change detection~\cite{changelisa2026,korkmaz2026referring}, count as LCU only to the extent that test queries go beyond a fixed list of class names.}

\revision{A query may also ask why a change occurred, and the answer is then an inference from the multitemporal images. We therefore distinguish semantic interpretation (what changed), descriptive explanation (a caption of the visible change), reasoning (an answer inferred from the images in response to a question), and causal attribution (the identification of the cause of a change). LCU benchmarks evaluate description and reasoning, but not causal attribution.}

\revision{The main characteristics of the LCU benchmarks in Table~\ref{tab:ldcu-benchmarks} are summarized below:}
\begin{itemize}
    \item \revision{Outputs have expanded from captions (e.g., LEVIR-CC) to joint masks and captions (LEVIR-MCI), question answering with grounding (QAG-360K), and multi-turn instruction following (ChangeChat).}
    \item \revision{Most benchmarks consist of bi-temporal optical images of urban and building changes and are often derived from existing CD datasets, as LEVIR-CC is from LEVIR-CD and CDVQA from SECOND. Examples include multispectral imagery (MOSAIC-SEN2-CC), SAR imagery (DisasterM3), and longer image sequences (DVL-Suite).}
    \item \revision{CDVQA generates questions from templates. LEVIR-CC uses human-written captions for changed pairs and five fixed reference captions for unchanged pairs~\cite{liu2022levircc}. TEOChatlas also includes single-image tasks.}
\end{itemize}

\begin{table}[!t]
\centering
\caption{\revision{Representative evaluation metrics by task.}}
\label{tab:eval-practice}
\footnotesize
\renewcommand{\arraystretch}{1.15}
\begin{tabularx}{\columnwidth}{@{}l>{\raggedright\arraybackslash}X@{}}
\toprule
\textbf{Task} & \textbf{Representative metrics} \\
\midrule
BCD & Precision, recall, F1, IoU (change class) \\
MCD & mIoU, SeK, \(F_{\mathrm{scd}}\) (semantic change); localization F1, damage F1 (building damage) \\
TCA & Event precision, recall, timing error (change timing); detection delay (online monitoring); SCOT (building tracking) \\
LCU & BLEU-4, METEOR, ROUGE-L, CIDEr-D (captioning); answer accuracy (question answering); mask IoU (grounding) \\
\bottomrule
\end{tabularx}
\end{table}

\subsection{\revision{Benchmark Evaluation Metrics}}
\label{subsec:benchmark-evaluation-metrics}

\revision{Each task returns a different output and requires different metrics (Table~\ref{tab:eval-practice}).}
\begin{itemize}
    \item \revision{\textit{BCD.} BCD returns a binary change map, so evaluation focuses on how many changes are missed and how many detections are false. Because unchanged pixels usually dominate, overall accuracy can remain high even when many changes are missed. Precision, recall, F1, and IoU are therefore usually computed for the change class, where precision decreases with false alarms and recall with missed changes. These scores also depend on the evaluation unit (pixels or objects), the object-matching rule, and the decision threshold, which are best reported with the results. In applications where missed changes are costly, such as emergency damage mapping, recall at a given false-alarm rate can be more informative.}
    \item \revision{\textit{MCD.} MCD assigns a class, transition, or damage grade to each changed unit, so evaluation considers both where change occurs and whether its class is correct. In semantic change detection, the SECOND protocol is commonly used. Its mIoU is averaged over the no-change and change classes and mainly reflects location. SeK multiplies a Kappa term computed without correctly classified no-change pixels by an exponential weight based on change IoU~\cite{yang2021second}. For \(F_{\mathrm{scd}}\), precision and recall divide the number of correctly classified changed pixels by all predicted and all reference changed pixels, respectively~\cite{ding2022bisrnet}. For building damage, BRIGHT reports separate F1 scores for building localization and damage classification~\cite{chen2025bright}. Since averages can hide rare transitions, class- and transition-level scores are also useful.}
    \item \revision{\textit{TCA.} TCA returns the timing of changes, object tracks, or event maps over a sequence, so evaluation also considers whether a change is found at the right time. The benchmarks listed here do not share a common timing protocol. For change timing, a detected event can be matched to a reference event within a stated time tolerance, with event precision and recall reported alongside the timing error of matched events. For online monitoring, the detection delay and the way false alarms are counted are also relevant. For building tracking, the SCOT metric of MUDS combines tracking with the detection of new buildings~\cite{vanetten2021muds}.}
    \item \revision{\textit{LCU.} LCU returns captions, answers, or regions, so evaluation considers whether the language output agrees with the observed change. BLEU-4, METEOR, ROUGE-L, and CIDEr-D compare generated captions with reference captions. A high score does not necessarily mean that the described change is correct, and a check against the images or spatial annotations is useful. It is also useful to report false change claims separately from errors in describing real changes. For question answering and grounding, answer accuracy and mask IoU are usually reported separately.}
\end{itemize}

\subsection{Challenges of Benchmarks}
\revision{Two problems limit how far benchmark results can be trusted and compared.}

\begin{itemize}
    \item \revision{\textit{Reference data quality.} Missing objects, boundary errors, and inconsistent labels have been reported in HRSCD, WHU-CD, and LEVIR-CD~\cite{daudt2019hrscd,zhang2022smdnet,sun2026msrnet}. A correct detection may be counted as a false positive if the object is missing from the reference map, and the same omission is treated as an error during training. In one damage assessment study, satellite- and drone-derived damage labels disagreed for 29\%--36\% of the buildings, depending on how the satellite views were selected~\cite{manzini2025damage}. RSCC uses model-generated captions, UCCD uses them for changed image pairs and five fixed captions for unchanged pairs, and RSRCC uses large language model (LLM)-generated question--answer pairs. All three studies report human evaluation on a subset of the generated annotations~\cite{chen2025rscc,gao2026uccd,kazoom2026rsrcc}. In MONITRS, captions generated from news reports can describe disaster impacts that are difficult to verify in Sentinel-2 imagery~\cite{revankar2025monitrs}. Reference errors can bias accuracy estimates~\cite{stehman2019accuracy,foody2010reference}, and the analysis must account for the sampling design~\cite{olofsson2014good}. On computer vision benchmarks, correcting labels changed some model rankings in COCO-ReM~\cite{singh2024cocorem}, while rankings remained mostly stable in another study~\cite{penquitt2026incomplete}. We found no study that tested how change detector rankings vary when the same predictions are scored with the same metrics against original and revised reference annotations.}
    \item \revision{\textit{Evaluation protocols and coverage.} Geometric and radiometric perturbations affect detectors to different degrees, so a score on the original test set can hide sensitivity to these conditions~\cite{shan2025nrcd}. Overall accuracy can remain high when unchanged pixels dominate, even if changes are missed~\cite{yang2021second}. Time-series benchmarks for urban growth and wildfire use different reference labels, sampling intervals, and metrics, which makes their scores difficult to compare. Several LCU benchmarks reuse the same source imagery. Among the benchmarks listed here, few provide observations from multiple sensors for the same sites over extended periods. DynamicEarthNet, for example, provides daily Planet Fusion imagery and auxiliary monthly Sentinel-2 imagery for the same sites~\cite{toker2022dynamicearthnet}.}
\end{itemize}

\section{Methodological Evolution Toward Multisource Change Understanding}\label{sec:related}
Classical methods mainly relied on image comparison, statistical decision rules, Bayesian and ``shallow'' machine-learning classifiers to separate changed from unchanged regions. Deep-learning methods then shifted the focus toward learned bi-temporal representations and dense change prediction. In multisource scenarios, change analysis must further handle sensor heterogeneity, resolution inconsistency, imperfect correspondence, temporal irregularity, and limited supervision. These requirements have led to four closely related capabilities: change representation learning, multisource alignment and spatiotemporal integration, task decomposition and multi-task learning, and label-efficient learning.

\begin{figure*}
    \centering
    \includegraphics[width=0.98\linewidth]{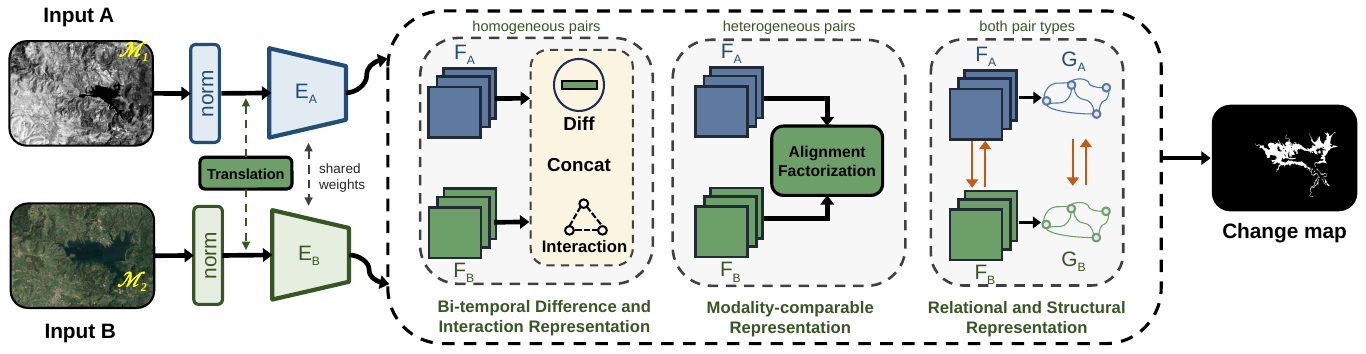}
    \caption{\revision{Representation learning beyond direct differencing. $\mathcal{M}_1$ and $\mathcal{M}_2$ denote the modalities of the two inputs, which are normalized per sensor (norm) and encoded by $E_A$ and $E_B$ into the features $F_A$ and $F_B$, or into the graphs $G_A$ and $G_B$.}}
    \label{fig:sec31}

\vspace{10pt}
\tableinfigure
\centering
\caption{\revision{Representative strategies for change representation learning beyond direct differencing.}}
\label{tab:compact_change_representation}
\renewcommand{\arraystretch}{1.12}
\setlength{\tabcolsep}{4.2pt}
\footnotesize
\begin{tabularx}{\textwidth}{
>{\raggedright\arraybackslash}p{2.85cm}
>{\raggedright\arraybackslash}p{4.65cm}
>{\raggedright\arraybackslash}p{5.05cm}
>{\raggedright\arraybackslash}X}
\toprule
\textbf{Representation strategy}
& \textbf{Representative methods}
& \textbf{Core principle}
& \textbf{Representative benchmarks} \\
\midrule

Bi-temporal difference representation
& FC-Siam~\cite{daudt2018fully}, IFN~\cite{zhang2020ifn}, SNUNet-CD~\cite{snunet2022}
& Siamese or dual-stream feature comparison through differencing, concatenation, dense skip connections, and multi-scale decoding
& OSCD, CDD, DSIFN-CD \\

\midrule

Bi-temporal interaction representation
& BIT~\cite{chen2021bit}, ChangeFormer~\cite{bandara2022changeformer}, CTD-Former~\cite{ctdformer2023}
& Transformer feature extraction before comparison or explicit interaction between bi-temporal features
& LEVIR-CD, WHU-CD, DSIFN-CD, CLCD \\

\midrule

Modality-comparable representation
& DHFF~\cite{jiang2020dhff}, DTCDN~\cite{li2021dtcdn}, DA-MSCDNet~\cite{zhang2022damscdnet}, CIBENet~\cite{huang2024cibenet}
& Common-space mapping, image translation, domain adaptation, and modality-bridging feature learning
& California, Shuguang, Gloucester I, Sardinia \\

\midrule

Factorized difference representation
& DADR-HCD~\cite{dai2024dadrhcd}
& Shared--specific decomposition and content--style separation
& Sardinia, Texas, OSCD \\

\midrule

Relational and structural representation
& SR-GCAE~\cite{SRGCAE}, FD-MCD~\cite{chen2023fourier}
& Graph relations and frequency-domain structural features
& Shuguang, Texas \\

\bottomrule
\end{tabularx}
\end{figure*}

\subsection{How Can Change Representations Be Constructed Beyond Direct Differencing?}
\label{subsec:change-representation}

As illustrated in Fig.~\ref{fig:sec31}, change representation has evolved along three related lines: bi-temporal feature comparison and interaction, cross-modal comparability, and relational or structural modeling. Table~\ref{tab:compact_change_representation} summarizes representative methods and evaluation benchmarks for each strategy.

\subsubsection{Bi-temporal Difference and Interaction Representations}
\revision{In homogeneous BCD, early deep models learned to predict pixel-wise changes from paired images~\cite{daudt2018fully}. IFN extracts features from each date in two weight-sharing streams and fuses them in a deeply supervised difference discrimination network~\cite{zhang2020ifn}. SNUNet-CD passes fused features from shallow layers to the decoder through dense skip connections, preserving fine-grained localization cues~\cite{snunet2022}.}

\revision{Transformers have been used for both feature extraction and cross-temporal interaction. ChangeFormer uses a Siamese hierarchical Transformer encoder to extract per-date features~\cite{bandara2022changeformer}. BIT concatenates semantic tokens from the two dates and encodes them jointly~\cite{chen2021bit}, while CTD-Former uses cross-temporal difference attention to model changes in feature relationships~\cite{ctdformer2023}. ChangeMamba and the change detection variant of RS-Mamba (RSM-CD) use state-space models to capture global context through selective scans that scale linearly with sequence length~\cite{chen2024changemamba,zhao2024rsmamba}.}

\subsubsection{Modality-comparable Representations}

Heterogeneous and multimodal CD introduces a different representation problem. Optical reflectance, SAR backscatter, infrared response, hyperspectral signatures, DSM height, and map-derived labels describe different physical properties of the scene. A large feature discrepancy may therefore reflect a sensing gap rather than a land-surface change, whereas a true change may be weak or absent in one modality.

\revision{One line of work makes the two modalities comparable before change inference by translating images into a common domain~\cite{li2021dtcdn}, aligning feature distributions through domain adaptation~\cite{zhang2022damscdnet}, or separating shared content from modality-specific style~\cite{dai2024dadrhcd}. An unsupervised translation approach uses an affinity-based prior to down-weight likely changed pixels in the translation loss~\cite{luppino2022affinity}. Other methods learn cross-modal features without manual change labels. CFRL and AEKAN learn shared cross-modal features by combining reconstruction with commonality constraints~\cite{liu2025cfrl,liu2025aekan}. CFAT-MCD uses DCT-based features and pseudo-labels~\cite{pu2025cfat}, while IWCL learns shared features in the wavelet domain~\cite{xu2026iwcl}.}

\begin{figure*}[t]
    \centering
    \includegraphics[width=0.98\linewidth]{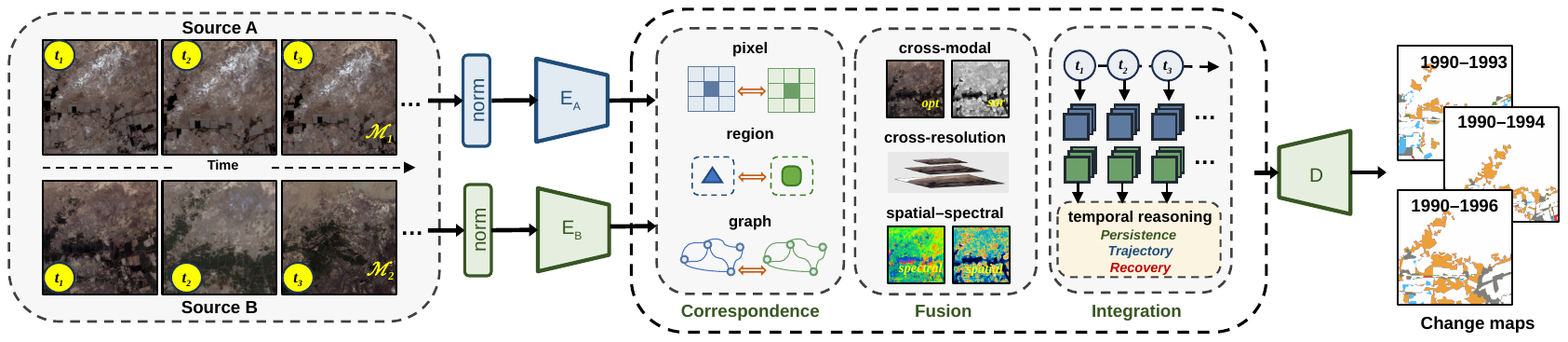}
    \caption{\revision{Multisource correspondence and spatiotemporal integration for change understanding. Two sources with modalities $\mathcal{M}_1$ and $\mathcal{M}_2$ observe the same area at times $t_1, t_2, t_3, \ldots$ The decoder $D$ illustrates change maps for several intervals sharing a reference date.}}
    \label{fig:sec32}

\vspace{10pt}
\tableinfigure
\centering
\caption{\revision{Representative strategies for multisource correspondence and spatiotemporal information integration.}}
\label{tab:compact_multisource_integration}
\renewcommand{\arraystretch}{1.12}
\setlength{\tabcolsep}{4.2pt}
\footnotesize
\begin{tabularx}{\textwidth}{
>{\raggedright\arraybackslash}p{2.85cm}
>{\raggedright\arraybackslash}p{4.65cm}
>{\raggedright\arraybackslash}p{5.05cm}
>{\raggedright\arraybackslash}X}
\toprule
\textbf{Integration type}
& \textbf{Representative methods}
& \textbf{Core principle}
& \textbf{Representative benchmarks} \\
\midrule

Cross-source correspondence
& HOPC/HOPCncc \cite{ye2017hopc}, RIFT \cite{li2020rift}, ASTC \cite{yang2024sasf}, OSR-Net \cite{zhang2026osrnet}, ChangeRD \cite{jing2025changerd}
& Spatial, structural, region-level, or object-level correspondence across heterogeneous observations
& LEVIR-CD, WHU-CD, CDD \\

\midrule

Cross-modal fusion
& MMCD \cite{liu2024multitask}, CIBENet \cite{huang2024cibenet}, HeteCD \cite{jing2025hetecd}
& Complementary sensor responses integrated through input-, feature-, or decision-level interaction
& Hi-BCD, Gloucester I, Shuguang, HTCD \\
\midrule

Cross-resolution and cross-platform fusion
& SUNet~\cite{shao2021sunet}, SRCDNet~\cite{liu2022srcdnet}
& Multiscale, cross-platform, or viewpoint-dependent information
& HTCD, CDD \\

\midrule

Spatiotemporal integration and temporal reasoning
& L-UNet~\cite{papadomanolaki2021deep}, GSTM-SCD~\cite{liu2025gstm}
& Temporal context for persistence, trajectories, event progression, reversibility, and process-level change
& MUDS (SpaceNet 7), DynamicEarthNet, WUSU \\
\bottomrule
\end{tabularx}
\end{figure*}

\subsubsection{Relational and Structural Representations}

\revision{Cross-modal alignment makes image features more comparable. Relational and structural methods use relationships among pixels or regions as additional evidence of change. Some unsupervised methods assume that these relationships are approximately preserved across sensors in unchanged areas, as in structural relationship graph learning~\cite{SRGCAE}. CGSL learns shared structural features across modalities from graphs, while DGKAN builds spectral similarity and spatial neighborhood graphs to extract common features~\cite{xu2025cgsl,liu2026dgkan}. FD-MCD analyzes local structural relationships in the Fourier domain and nonlocal relationships in the graph Fourier domain~\cite{chen2023fourier}.}

\subsection{How Can Multisource Change Information Be Integrated from Cross-modal Fusion to Spatiotemporal Fusion?}

Integrating multisource observations calls for establishing spatial correspondence and combining complementary information across sensors, resolutions, or dates.
Fig.~\ref{fig:sec32} organizes the main integration pathways from cross-source correspondence to spatiotemporal reasoning, and Table~\ref{tab:compact_multisource_integration} lists representative methods and benchmarks for each type.

\subsubsection{Cross-source Correspondence}

\revision{Optical--SAR, optical--DSM, satellite--UAV, and multiresolution pairs often exhibit radiometric and geometric discrepancies.
Several registration descriptors use structural cues~\cite{ye2017hopc,li2020rift,yang2024sasf}. OSR-Net addresses optical--SAR registration, while ChangeRD integrates registration into the change detector~\cite{zhang2026osrnet,jing2025changerd}. NRCD applies eight simulated perturbations to the second-date images of three registered optical change detection datasets. On LEVIR-CD, random rotations and perspective transformations substantially reduce IoU~\cite{shan2025nrcd}.}

\subsubsection{Cross-modal and Cross-resolution Fusion}

\revision{Given approximate correspondence, observations can be combined at different stages of change detection (Fig.~\ref{fig:sec32} and Table~\ref{tab:compact_multisource_integration}). At the input level, DTCDN translates heterogeneous images into a common modality before change detection~\cite{li2021dtcdn}. At the feature level, MMCD fuses image and DSM features through cross-attention~\cite{liu2024multitask}, while HeteCD aligns optical and SAR features with a consistency loss and models their differences through spatiotemporal attention~\cite{jing2025hetecd}. For images with different spatial resolutions, SUNet fuses features extracted from satellite and UAV images at their respective input resolutions~\cite{shao2021sunet}, while SRCDNet super-resolves the coarser image before comparison~\cite{liu2022srcdnet}.}

\begin{figure*}[t]
    \centering
    \includegraphics[width=0.98\linewidth]{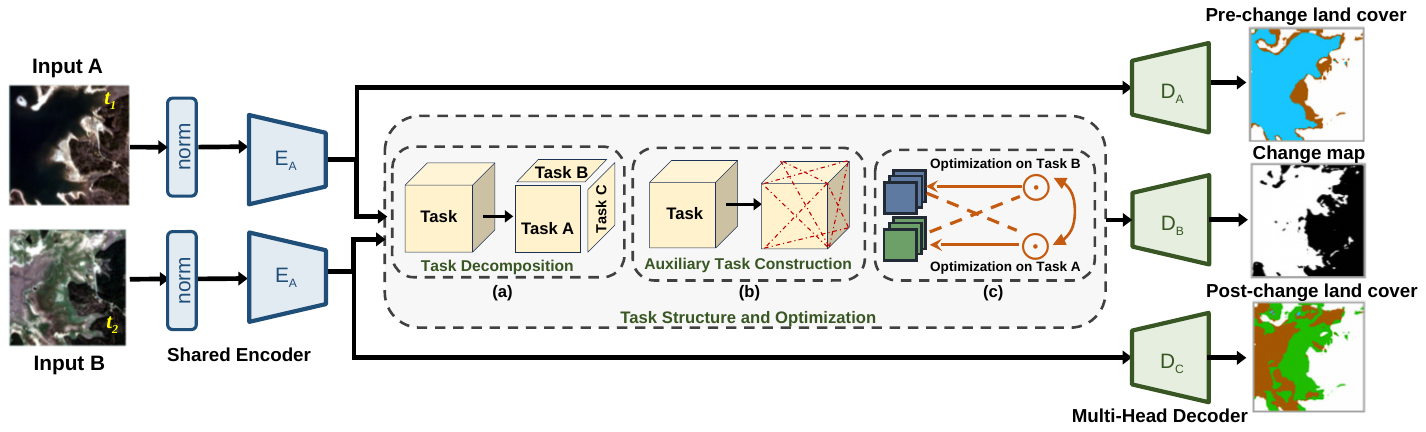}
    \caption{\revision{Task-structured change understanding through multi-task learning. A shared encoder processes the images of the two dates $t_1$ and $t_2$. The decoders $D_A$, $D_B$, and $D_C$ return the pre-change land cover, the change map, and the post-change land cover.}}
    \label{fig:sec33}

\vspace{10pt}
\tableinfigure
\centering
\caption{\revision{Representative task-structured learning strategies for semantic, object-level, and physical change understanding.}}
\label{tab:compact_task_decomposition_mtl}
\renewcommand{\arraystretch}{1.12}
\setlength{\tabcolsep}{4.2pt}
\footnotesize
\begin{tabularx}{\textwidth}{
>{\raggedright\arraybackslash}p{2.85cm}
>{\raggedright\arraybackslash}p{4.65cm}
>{\raggedright\arraybackslash}p{5.05cm}
>{\raggedright\arraybackslash}X}
\toprule
\textbf{Task form}
& \textbf{Representative methods}
& \textbf{Core principle}
& \textbf{Representative benchmarks} \\
\midrule

Semantic transition modeling
& HRSCD MTL baseline~\cite{daudt2019hrscd}, Bi-SRNet~\cite{ding2022bisrnet}, ChangeMask~\cite{zheng2022changemask}, MTSCD-Net~\cite{cui2023mtscd}, HGINet~\cite{long2024hginet}
& Decompose SCD into temporal semantic segmentation, binary change detection, and semantic transition reasoning
& HRSCD, SECOND, Hi-UCD \\

\midrule

Object-level and damage assessment
& Building CD MTL~\cite{liu2019dtcdscn}, ChangeOS~\cite{zheng2021changeos}, BRIGHT-based damage assessment~\cite{chen2025bright}
& Move from pixel-wise localization to object condition, building state, and ordinal damage level
& WHU-CD, xBD, BRIGHT \\

\midrule

Geometry- and height-aware change
& 
MMCD~~\cite{liu2024multitask},
ChangeDA~\cite{meng2025changeda}, ME-CPT~\cite{zhang2026me}, MISNet~\cite{zhan2026misnet}, HATFormer~\cite{liu2025hatformer},
HPMoE~\cite{liu2027height}
& Couple 2D semantic change with height variation, depth cues, DSM information, or 3D structural interpretation
& SMARS, 3DCD, Hi-BCD \\

\midrule

Auxiliary-task regularization
& Band reweighting~\cite{wu2024multitask}, boundary-aware CD~\cite{long2025bgsnet,tang2025semantic}, CD-captioning MTL~\cite{shi2024ctmtnet}, prior-map guidance~\cite{long2025smgnet}
& Use auxiliary tasks or prior maps to guide change prediction
& SECOND, HRSCD, LEVIR-CDC, WHU-CDC \\

\midrule

Cross-task consistency and optimization
& ClearSCD \cite{tang2024clearscd}, cosine-based semantic consistency \cite{long2024hginet}, height-threshold consistency \cite{liu2024multitask}, TripleS \cite{tan2025triples}
& Balance semantic segmentation, BCD, transition inference, and auxiliary tasks through consistency losses or task-specific optimization
& SECOND, HRSCD, Hi-BCD \\
\bottomrule
\end{tabularx}
\end{figure*}

\subsubsection{Spatial--Spectral and Spatiotemporal Integration}

\revision{Spatial--spectral integration is important for multispectral and hyperspectral change analysis because some material or land-cover transitions are more evident in spectral signatures than in spatial texture. Representative designs include differential band reweighting~\cite{wu2024multitask} and graph Transformers over bi-temporal hyperspectral images~\cite{zhao2023gtranscd}. Spatiotemporal integration addresses a different constraint: fine-resolution sensors provide detailed geometry but sparse observations, whereas coarse-resolution sensors revisit more often with less spatial detail. Spatiotemporal fusion combines the two to reconstruct fine-resolution images at more dates~\cite{sun2025stfusionreview}. For change inference, CCDC fits a temporal model to all valid Landsat observations and flags a break when consecutive observations deviate from it~\cite{zhu2014ccdc}; later variants support near-real-time monitoring~\cite{ye2021sccd} and the detection of gradual forest degradation~\cite{chen2021ccdcsma}. The detected breaks estimate change timing and magnitude, which most deep-learning TCA benchmarks in Table~\ref{tab:mtcd-datasets} do not score. Deep sequence models include L-UNet, which adds convolutional LSTM blocks at each encoder level~\cite{papadomanolaki2021deep}, and GSTM-SCD, which combines graph-enhanced state-space modeling with bidirectional temporal scanning~\cite{liu2025gstm}. The benchmarks in Table~\ref{tab:mtcd-datasets} target semantic change~\cite{toker2022dynamicearthnet}, object tracking~\cite{vanetten2021muds}, and event progression~\cite{zhao2025tssatfire}.}

\subsection{How Can Change Acquire Semantic Meaning through Task Decomposition and Multi-task Learning?}
\label{subsec:task_decomposition_mtl}

\revision{Multi-task learning can couple change localization with semantic, geometric, or damage-related predictions by feeding a shared representation of bi-temporal or multisource observations into task-specific heads~\cite{fontana2024multitask}. Fig.~\ref{fig:sec33} illustrates this architecture for semantic change detection, and Table~\ref{tab:compact_task_decomposition_mtl} summarizes representative task-structured learning strategies.}

\subsubsection{Task Decomposition and Multi-head Architectures}
\label{subsubsec:task_decomposition_multihead}

Semantic change detection is the most common example of task decomposition. Instead of predicting a transition map directly, many methods learn temporal semantic segmentation and binary change detection jointly and use their consistency to constrain valid semantic transitions.
Direct transition classification follows the logic of compound classification~\cite{bruzzone1997iterative}. The number of possible transition classes grows quadratically with the number of land-cover classes~\cite{daudt2019hrscd}. The decomposed design follows the logic of post-classification comparison~\cite{bovolo2015time}.
Bi-SRNet uses a semantic consistency loss to constrain the two per-date predictions~\cite{ding2022bisrnet}.
\revision{The same idea extends beyond land-cover transitions. ChangeOS couples building localization with damage classification~\cite{zheng2021changeos}, and BRIGHT provides a multimodal benchmark for this task~\cite{chen2025bright}. Geometry-aware models add depth cues~\cite{meng2025changeda}, height estimation~\cite{liu2025hatformer,liu2027height}, or point-cloud semantics~\cite{zhang2026me}. In these settings, multi-head prediction turns change analysis from mask generation into structured interpretation.}
\subsubsection{Auxiliary Tasks and Multi-task Optimization}
\label{subsubsec:auxiliary_tasks_mtl_optimization}

\revision{Auxiliary tasks and feature constraints provide additional supervision for change prediction. Outside change detection, multiple auxiliary tasks have also been used to extract complementary features for hyperspectral image classification with few labels~\cite{10409251}. Examples in change detection include band reweighting for hyperspectral change detection~\cite{wu2024multitask} and MK-MMD feature alignment for heterogeneous change detection~\cite{zhang2022damscdnet}. MTDN jointly learns SAR despeckling and change detection, using change-derived attention and a masked despeckling loss that focuses on predicted unchanged regions~\cite{li2025multi}. Boundary supervision provides additional localization cues~\cite{long2025bgsnet,tang2025semantic}. CTMTNet predicts change captions alongside change masks~\cite{shi2024ctmtnet}, while SMGNet uses pre-change land-cover maps as priors for semantic change detection~\cite{long2025smgnet}.}

\begin{table*}[t]
\centering
\caption{\revision{Representative label-efficient learning strategies for change detection and change understanding.}}
\label{tab:limited_supervision_taxonomy}
\renewcommand{\arraystretch}{1.12}
\setlength{\tabcolsep}{4.1pt}
\footnotesize
\begin{tabularx}{\textwidth}{
>{\raggedright\arraybackslash}p{2.85cm}
>{\raggedright\arraybackslash}p{4.65cm}
>{\raggedright\arraybackslash}p{5.05cm}
>{\raggedright\arraybackslash}X}
\toprule
\textbf{Learning strategy} & \textbf{Representative methods} & \textbf{Main mechanism} & \textbf{Required supervision} \\
\midrule

Semi-supervised learning
& SemiCDNet \cite{peng2020semicdnet}, RCL \cite{wang2022rcl}, STCRNet \cite{wang2023stcrnet}, CutMix-CD \cite{chen2024cutmixcd}, CPC \cite{tang2024mcrcd}
& Pseudo-labeling, consistency regularization, perturbation learning, contrastive regularization, and uncertainty refinement
& Few dense masks + unlabeled pairs \\
\midrule
Coarse weak supervision
& FCD-GAN~\cite{FCD-GAN}, TransWCD~\cite{li2024transwcd}, ESAM-CD~\cite{ESAM-CD}, AdvCP~\cite{zhao2025advcp}
& CAM generation, pseudo-mask refinement, adversarial learning, segmentation priors, and class prompting
& Image-, patch-, region-, or class-level labels \\
\midrule
Sparse and single-temporal supervision
& SG-SRF~\cite{SG-SRF}, SHIFT~\cite{SHIFT}, SGCA~\cite{zheng2026sgca}, ChangeStar2~\cite{zheng2024changestar2}
& Sparse localization cues or unpaired semantic annotations used to replace dense bi-temporal masks
& Points, scribbles, sparse regions, boxes, or single-temporal semantic labels \\
\midrule
Self-supervised and contrastive pretraining
& SSLChange~\cite{zhao2024sslchange}, CROMA~\cite{fuller2023croma}, DDPM-CD~\cite{bandara2025ddpmcd}
& Reconstruction, masked modeling, contrastive learning, and cross-modal pretext tasks for transferable representations
& Unlabeled single-temporal, bi-temporal, or multimodal observations \\
\midrule
Self-supervised learning on the target pair
& Self-DCF~\cite{hou2025selfdcf}
& Difference contrast learning followed by thresholding
& Unlabeled target image pair \\
\midrule
Generative augmentation and synthetic supervision
& ChangeAnywhere~\cite{tang2024changeanywhere}, Changen2~\cite{zheng2025changen2}, ChangeDiff~\cite{zang2025changediff}
& Synthetic image pairs, change masks, semantic labels, or pseudo supervision
& Generated pairs, synthetic masks, semantic labels, or pseudo labels \\

\bottomrule
\end{tabularx}
\end{table*}

\revision{Tasks may learn at different rates and produce gradients of different magnitudes. With a simple sum of losses, tasks with larger gradients can dominate updates to shared parameters, motivating adaptive loss weighting~\cite{chen2018gradnorm}. Cross-task constraints offer another way to coordinate predictions. ClearSCD combines contrastive learning with a bi-temporal semantic correlation constraint on decoded features~\cite{tang2024clearscd}. HGINet uses a cosine loss to align semantic predictions at unchanged pixels and penalize positive cosine similarity at changed pixels~\cite{long2024hginet}. MMCD links semantic change predictions to soft-thresholded height changes~\cite{liu2024multitask}. TripleS uses stepwise training to reduce task interference~\cite{tan2025triples}. How task relatedness affects joint learning and how to balance competing objectives remain open questions.}

\subsection{How Can Change Models Learn Effectively under Limited Supervision?}

\revision{Dense pixel-level annotation remains a major bottleneck in remote sensing change analysis. In multisource settings, differences in sensor response and resolution, imperfect co-registration, and seasonal variation make reliable boundary annotation costly and sometimes ambiguous. Label-efficient methods reduce the need for exhaustive change masks through semi-supervised, weakly supervised, self-supervised, or unsupervised learning~\cite{ding2025sampleefficient}. Few-shot and zero-shot evaluation protocols allow a small number of labeled target examples or none, respectively. UniCD supports fully supervised, weakly supervised, unsupervised, and mixed-supervision learning within a single framework by accommodating pixel-level masks, image-level labels, and unlabeled image pairs~\cite{jiang2026unicd}. Unsupervised deep methods can compare learned features or train on pseudo-labels obtained from classical methods such as change vector analysis~\cite{ding2025sampleefficient}. Table~\ref{tab:limited_supervision_taxonomy} summarizes representative strategies and their supervision requirements.}

\subsubsection{Semi-supervised Learning}

\revision{Semi-supervised CD learns from a small set of densely annotated bi-temporal pairs together with a larger pool of unlabeled pairs. Most methods generate additional supervision through pseudo-labeling~\cite{wang2023stcrnet}, consistency under input mixing~\cite{chen2024cutmixcd} or under perturbations of inputs, features, or networks~\cite{tang2024mcrcd}, adversarial training~\cite{peng2020semicdnet}, or contrastive regularization~\cite{wang2022rcl}. Its main limitation is error reinforcement: uncertain boundaries, foreground--background imbalance, and modality-induced appearance differences may be amplified as pseudo changes. Multisource semi-supervised CD thus requires pseudo-label selection and consistency constraints that are aware of both temporal change and cross-sensor discrepancy.}

\subsubsection{Weak and Sparse Supervision}

\revision{Weak and sparse supervision reduces the reliance on dense change masks by using coarser or incomplete annotations. Image-, patch-, region-, and class-level annotations are usually converted into pixel-level cues through class activation maps (CAMs)~\cite{li2024transwcd}, CAM refinement with segmentation priors~\cite{ESAM-CD}, adversarial learning~\cite{FCD-GAN}, or class prompting~\cite{zhao2025advcp}. These cues reduce annotation cost, but they may be noisy, spatially incomplete, or weak near object boundaries. Sparse supervision provides stronger localization hints through points, boxes, regions, or scribbles without requiring full mask annotation, which is useful in heterogeneous change detection, where scribbles can indicate changed regions without tracing exact boundaries~\cite{SG-SRF,SHIFT,zheng2026sgca}. Single-temporal supervision offers another compromise by learning change detectors from unpaired semantic annotations rather than explicit bi-temporal masks, with change targets derived from the individual segmentation masks~\cite{zheng2024changestar2}. The key difficulty is to bridge coarse semantics, sparse localization, and temporal change reasoning without introducing systematic pseudo-label bias.}

\subsubsection{Self-supervised and Generative Learning}
\label{subsubsec:ssl-generative}

\revision{Self-supervised learning reduces dependence on dense change annotations by learning from unlabeled single-temporal, bi-temporal, or multimodal observations. The resulting representations can support downstream change detection with limited labeled data. SSLChange uses a domain adapter to generate a transferred view of a single-temporal image for contrastive pretraining~\cite{zhao2024sslchange}, while DDPM-CD uses a pretrained diffusion model as a feature extractor and fine-tunes a lightweight change classifier with change labels~\cite{bandara2025ddpmcd}. CROMA combines radar--optical contrastive learning with masked reconstruction for general remote sensing pretraining~\cite{fuller2023croma}. Self-DCF instead learns directly from the target image pair and thresholds the resulting difference map without labeled fine-tuning~\cite{hou2025selfdcf}.}

\revision{Generative learning alleviates data scarcity by generating additional examples for underrepresented change patterns. ChangeAnywhere generates bi-temporal images and binary change masks from single-date semantic data~\cite{tang2024changeanywhere}. Changen2 simulates stochastic change processes to generate multi-temporal sequences with semantic and change labels for pretraining~\cite{zheng2025changen2}, and ChangeDiff uses text prompts to generate layouts that yield images and corresponding semantic masks~\cite{zang2025changediff}. Synthetic data are most useful when spatial layout, temporal semantics, object geometry, and sensor consistency remain close to real observations.}

\section{Foundation-Model-Driven Paradigm Shift in Multisource Change Understanding}\label{sec:methodology}
\begin{figure*}[t]
\centering
\includegraphics[width=\textwidth]{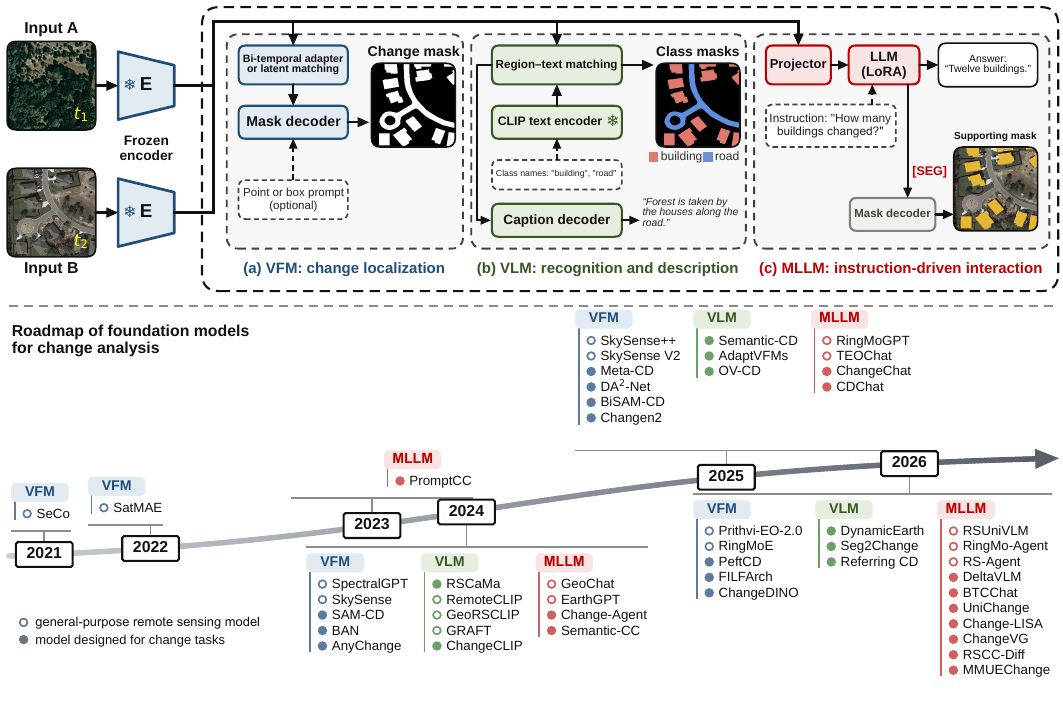}
\caption{\revision{Foundation models for change analysis. Top: (a)--(c) schematic pipelines illustrated with a LEVIR-MCI test pair~\cite{liu2024changeagent}. The three mask views are derived from the same reference mask. The description is a LEVIR-CC reference caption~\cite{liu2022levircc}. The counting answer comes from the Change-Agent demonstration in~\cite{liu2024changeagent}. Bottom: selected foundation models and change-specific adaptations grouped by model family and by the proceedings or journal volume year.}}
\label{fig:fm_change_understanding_timeline}
\end{figure*}

\revision{We distinguish three uses of foundation models in change analysis: visual transfer for localization, image--text alignment for recognition and description, and instruction following for interactive interpretation~\cite{liu2024changeagent,irvin2025teochat}. Fig.~\ref{fig:fm_change_understanding_timeline}(a)--(c) illustrates representative visual foundation model (VFM), vision--language model (VLM), and multimodal large language model (MLLM) pipelines for these functions, and the roadmap groups models and agents by publication year and model family. It includes general-purpose remote sensing models and change-specific methods that build on pretrained models.}

\subsection{Visual Foundation Models for Change Localization}

\revision{Visual foundation models provide spatial and spectral representations that can be transferred to change detection. Remote sensing pretraining captures different properties of remote sensing data, including seasonal variation in SeCo~\cite{manas2021seasonal}, temporal and multispectral structure in SatMAE~\cite{cong2022satmae}, and spatial--spectral dependencies in SpectralGPT~\cite{hong2024spectralgpt}. Other models broaden the temporal or modality coverage of pretraining. Prithvi-EO-2.0 uses multitemporal optical imagery~\cite{szwarcman2025prithvi}, the SkySense family incorporates time series of multispectral optical and SAR observations~\cite{guo2024skysense,wu2025skysensepp,zhang2025skysensev2}, and RingMoE is pretrained on optical, multispectral, and both complex-valued and amplitude SAR imagery~\cite{bi2026ringmoe}. For change localization, the pretrained representations must be compared across dates, either directly or through learned cross-temporal interactions, to produce change maps.}

\revision{Three strategies adapt visual foundation models for change localization. Fig.~\ref{fig:fm_change_understanding_timeline}(a) illustrates training-free temporal comparison and temporal adaptation.}
\begin{itemize}
    \item \revision{\textit{Temporal comparison without change-task training.} AnyChange compares bi-temporal features in the latent space of the Segment Anything Model (SAM)~\cite{kirillov2023segment} and supports point queries for object-level changes without additional training~\cite{zheng2024anychange}. BiSAM-CD uses SAM2 to track objects in both temporal directions from spatial prompts and cross-checks the resulting masks to suppress spurious changes. Its evaluation includes both automatically generated prompts and ground-truth mask prompts~\cite{qin2025bisamcd}.}
    \item \revision{\textit{External adaptation with frozen backbones.} SAM-CD and Meta-CD attach convolutional adapters to frozen FastSAM, and SAM-CD also includes a semantic learning branch~\cite{adaptingSAMChange2024,gao2025metacd}. BAN bridges foundation-model features to a bi-temporal adaptation branch~\cite{li2024ban}. ChangeDINO fuses frozen DINOv3 features with a lightweight Siamese network~\cite{cheng2026changedino}.}
    \item \revision{\textit{Parameter-efficient adaptation within the backbone.} PeftCD inserts either low-rank adaptation (LoRA) or adapter modules into a weight-sharing Siamese encoder built on SAM2 or DINOv3~\cite{dong2026peftcd}. FILFArch adapts SAM with frequency-domain bi-temporal interaction in its LoRA modules~\cite{samfdn2026}, while DA$^2$-Net uses hierarchical LoRA in SAM2~\cite{ning2025da2net}.}
\end{itemize}

\subsection{Vision--Language Models for Open-Vocabulary Recognition and Description}
\label{subsec:vlm-ovcd}

\revision{Vision--language models associate image features with textual categories and descriptions. RemoteCLIP and GeoRSCLIP learn transferable image--text representations from remote sensing annotations and large image--text corpora~\cite{liu2024remoteclip,zhang2024rs5m}. GRAFT connects satellite imagery to language-aligned features through co-located ground photographs~\cite{mall2024graft}. Their use in change analysis depends on how language participates in temporal comparison and prediction.}

\revision{Three settings should be distinguished:}
\begin{itemize}
    \item \revision{\textit{Language priors for semantic labeling.} ChangeCLIP selects category names for each image from a predefined vocabulary and uses the resulting text features to guide change decoding~\cite{dong2024changeclip}. This enriches semantic representation without establishing open-vocabulary prediction. AdaptVFMs-RSCD uses adapted FastSAM and Contrastive Language--Image Pre-training (CLIP) to obtain semantic maps for each date and detect semantic changes~\cite{jiang2025adaptvfms}.}
    \item \revision{\textit{Open-vocabulary change recognition.} Semantic-CD separates binary change localization from text-guided semantic identification~\cite{semanticcd2025}. OV-CD combines promptable segmentation and dense correspondence with vision--language recognition to select change categories of interest~\cite{zhuang2025ovcd}. DynamicEarth compares alternative orderings of mask proposal, temporal comparison, and semantic identification~\cite{li2026dynamicearth}, whereas Seg2Change trains a category-agnostic change head on annotated data before assigning open-vocabulary labels~\cite{su2026seg2change}. RCDNet conditions a trained change detector on CLIP-encoded category prompts, with inconsistent zero-shot results for unseen categories~\cite{korkmaz2026referring}.}
    \item \revision{\textit{Change description.} Early remote sensing captioning methods combined CNN encoders with recurrent or support-vector decoders~\cite{hoxha2022change}. RSICCformer established the LEVIR-CC setting with cross-temporal Transformer modeling~\cite{liu2022levircc}. Chg2Cap uses hierarchical self-attention to locate change-related features~\cite{chang2023chg2cap}. RSCaMa uses the pretrained CLIP image encoder and state-space layers to extract change features before a task-specific language decoder~\cite{liu2024rscama}. Caption evaluation should verify annotated change facts in addition to measuring overlap with reference text, particularly when reference descriptions are generated automatically~\cite{ricci2026captioning}.}
\end{itemize}

\subsection{\revision{Multimodal Large Language Models and Agents for Change Interpretation}}

\revision{Multimodal large language models (MLLMs) combine visual representations with an LLM to generate responses conditioned on natural language instructions. Remote sensing models and agents provide different capabilities relevant to change interpretation. GeoChat supports image- and region-level dialogue~\cite{kuckreja2024geochat}. RingMoGPT integrates bi-temporal change captioning into a broader vision--language framework~\cite{wang2025ringmogpt}, and RSUniVLM supports both change captioning and change detection~\cite{liu2026rsunivlm}. EarthGPT and RingMo-Agent support the interpretation of optical, SAR, and infrared imagery~\cite{zhang2024earthgpt,hu2026ringmoagent}, while RS-Agent organizes remote sensing workflows through task planning and tool calls~\cite{xu2026rsagent}. TEOChat takes temporal Earth observation sequences as input and supports tasks such as change detection and change question answering~\cite{irvin2025teochat}. Support for multiple sensors therefore does not by itself demonstrate temporal change interpretation, which must be evaluated on observations acquired at different dates.}

\revision{Change-specific approaches can be grouped by the role of language in generating outputs and organizing the analysis:}
\begin{itemize}
    \item \revision{\textit{Language generation from bi-temporal features.} These methods generate descriptions from visual features extracted from two dates. PromptCC conditions a frozen LLM on learned prompts, while Semantic-CC combines a SAM-based encoder, pixel-level change guidance, and a Vicuna decoder~\cite{liu2023promptcc,semanticcc2024}. Subsequent methods, including BTCChat, CDChat, and RSCC-Diff, improve difference feature extraction, vision--language adaptation, or training supervision for change captioning~\cite{lichat2026,cdchat2025,yang2026rsccdiff}.}
    \item \revision{\textit{Instruction-conditioned answers and masks.} These methods use instructions or task prompts to specify the requested output. ChangeChat and DeltaVLM support instruction following and multi-turn queries about changes~\cite{deng2025changechat,deng2025deltavlm}. ChangeVG is instruction-tuned on ChangeIMTI, which covers change captioning, binary change classification, counting, localization, and multi-turn dialogue~\cite{xue2026changeimti}. Change-LISA maps language instructions to change masks~\cite{changelisa2026}. UniChange jointly learns binary and semantic change detection across datasets and uses text prompts to specify which type of mask to predict~\cite{unichange2025}.}
    \item \revision{\textit{Agent-based change analysis.} In these systems, an LLM interprets the user request and coordinates the analysis through task planning and tool calls. Change-Agent integrates tools for change detection, captioning, and counting~\cite{liu2024changeagent}. MMUEChange extends tool-assisted change analysis to heterogeneous urban data~\cite{xiao2026mmuechange}.}
\end{itemize}

\section{Open Challenges and Future Directions}\label{sec:results}
\subsection{\revision{Technical Bottlenecks and Near-Term Work}}
\label{subsec:technical-bottlenecks}

\subsubsection{Multisource Alignment}
\revision{Many multisource change detection methods are developed and evaluated for specific sensor or platform combinations, often on a few single-scene image pairs~\cite{shao2021sunet,xiao2022cacd}, leaving their transfer to new regions, sensors, or spatial resolutions to be established. Correspondence models that account for acquisition geometry and sensor response could help distinguish changes of interest from apparent differences caused by shadows, occlusion, or relief displacement, and could account for seasonal variation where relevant.}

\subsubsection{Process-aware Modeling}
\revision{Many changes unfold as continuous or intermittent processes, as illustrated by urban construction and wildfire spread~\cite{zhao2025tssatfire,vanetten2021muds}. Two observations can reveal the net change between dates, but generally cannot resolve its onset or intervening trajectory. Denser time series can help characterize that trajectory, although usable observations may be irregularly spaced, incomplete, or noisy. Distinguishing persistent change from transient variation and abrupt events from gradual trends therefore requires explicit temporal modeling~\cite{zhu2014ccdc}. Spatiotemporal models that accommodate variable-length sequences, irregular observation intervals, and dynamics at multiple temporal scales could help estimate when changes began, how they progressed, and whether they persisted or conditions subsequently recovered.}

\subsubsection{Limited Supervision}
\revision{As change analysis moves beyond binary masks, different tasks may require annotations for land-cover transitions, object trajectories, damage levels, height changes, or language outputs, which are costly to produce at scale. In multisource imagery, misregistration, speckle, and occlusion complicate cross-date matching and the delineation of change boundaries. Weak labels may provide incomplete spatial cues, pseudo-labels can propagate errors, and synthetic samples may differ from real observations. Future work should make weak supervision more reliable, learn from unlabeled multisource observations, and account for uncertainty when selecting pseudo-labels.}

\subsubsection{\revision{Benchmark and Evaluation Standardization}}
\label{subsec:eval-standardization}
\revision{Errors in reference labels can bias reported accuracy~\cite{foody2010reference}. When unchanged pixels dominate, overall accuracy can remain high even if a model misses all changes~\cite{yang2021second}. Train--test leakage further compromises evaluation, as documented for one preprocessed WHU-CD split~\cite{corley2024reality}. Reliable comparisons require verified reference labels and spatially disjoint training and test sets. They should also use task-appropriate metrics, such as change-class F1 for binary change detection, and evaluate strong baselines under matched training and evaluation settings~\cite{rolih2025bethechange,marsocci2024pangaea}.}

\subsection{\revision{Longer-Term Research Directions}}
\label{subsec:longer-term}
\revision{The longer-term directions follow three related questions: whether models can answer directional change queries, whether their answers can be verified against the observations, and whether the reference annotations used to evaluate those answers are reliable.}

\subsubsection{Open-Vocabulary Semantic Transitions}
Most semantic change detectors predict transitions among predefined land-cover classes. Open-vocabulary methods allow users to query changes involving a target class. A directional query such as vegetation to buildings requires identifying the land cover of the same region at both dates and preserving the direction of change. A long-term goal is to support such queries for categories expressed in natural language.

\subsubsection{Trustworthy Foundation Models}
Change maps and descriptions should be verifiable against the observations from which they are derived. A model may correctly identify an object yet misreport when or how it changed. Multisource benchmarks that pair repeated observations of the same sites with time-specific reference annotations would allow these errors to be assessed across regions and acquisition conditions. Models should express uncertainty when the available observations cannot resolve a change. Attributing an observed change to a specific event also requires independent evidence and a study design that accounts for competing explanations.

\subsubsection{\revision{Model-Assisted Revision of Reference Annotations}}
\revision{Model-assisted methods can correct spatial offsets in building-footprint annotations~\cite{xu2026omaf}. Proposed semantic revisions should be checked against observations from both dates and the benchmark's definition of change. Human corrections can guide automated label revision~\cite{jeon2026a2lc}, and reviewers should also look for omitted objects or changes that automated error detectors may miss~\cite{penquitt2026incomplete}. To quantify the effect of revision on reported scores, evaluate the same predictions against the original and revised reference annotations. To assess its effect on learning, train models with the original and revised training annotations under matched settings and evaluate both on the same independently verified test set.}

\section{Conclusion}\label{sec:conclusion}

\revision{This survey summarizes the evolution of multisource remote sensing change analysis from change detection (CD) to change understanding (CU) along two axes: tasks and methods. Along the task axis, we review benchmarks across four task families, from binary masks to semantic transitions, from image pairs to temporal processes, and from visual outputs to language-assisted interpretation. Along the method axis, we review how models represent change, align and integrate multisource and multitemporal data, decompose change tasks, and learn from limited labels, and how foundation models are adapted for change localization, open-vocabulary recognition and description, and instruction-driven interpretation. Despite advances in benchmarks and learning methods, reliable CU remains limited by cross-source inconsistencies, sparse or irregular temporal observations, annotation costs and errors, uneven evaluation practices, and difficulties interpreting changes beyond fixed vocabularies. Future research should improve cross-source alignment, model change processes, reduce reliance on dense annotations, support directional semantic queries, verify model outputs against the observations, and evaluate them against independently verified reference annotations.}


\end{document}